\documentclass[a4paper,fleqn]{cas-sc}

\ExplSyntaxOn
\cs_if_exist:NF \msg_term:n { \cs_new_protected:Npn \msg_term:n #1 { \iow_term:n {#1} } }
\cs_set:Npn \__first_footerline: { \group_begin: \small \sffamily \__short_authors: \group_end: }
\ExplSyntaxOff
\usepackage{hyperref}

\newcommand{\pideeprepo}{%
\url{https://github.com/BiswanathB/PI-DeepONet-Finance}}
\usepackage{subfigure}
\usepackage{graphicx}
\usepackage{booktabs}
\usepackage{multirow}
\newcolumntype{P}[1]{>{\raggedright\arraybackslash}p{#1}}
\usepackage{enumitem}
\usepackage{float}
\usepackage[section,above,below]{placeins}


\usepackage{amsthm}
\usepackage[numbers]{natbib}

\usepackage{algorithm}
\usepackage{algorithmic}
\usepackage[english]{babel}
\newtheorem{theorem}{Theorem}

\theoremstyle{definition}

\newtheorem{remark}[theorem]{Remark}

\newcommand{\R}{\mathbb{R}}
\newcommand{\dd}{\,\mathrm{d}}
\newcommand{\I}{\mathcal{I}}
\newcommand{\Vh}{\hat V}
\newcommand{\Lop}{\mathcal{L}}
\newcommand{\e}[2]{\ensuremath{#1{\times}10^{-#2}}}

\def\tsc#1{\csdef{#1}{\textsc{\lowercase{#1}}\xspace}}
\tsc{WGM}
\tsc{QE}
\tsc{EP}
\tsc{PMS}
\tsc{BEC}
\tsc{DE}

\begin{document}
\let\WriteBookmarks\relax
\def\floatpagepagefraction{1}
\def\textpagefraction{.001}
\shorttitle{Efficient PI-DeepONet for European and American option pricing}
\shortauthors{Kumar, Barman, Ray}

\title [mode = title]{Payoff-Lifted Physics-Informed Deep Operator Networks for Option Pricing under Jump-Diffusion and Stochastic-Volatility Models}

\author[1]{Alok Kumar}
\ead{iitianalok2709@gmail.com}

\author[1]{Biswanath Barman}
\ead{biswa.nit.rourkela@gmail.com}

\author[1]{Rajendra K. Ray$^{*}$}
\cortext[cor1]{Corresponding author}
\ead{rajendra@iitmandi.ac.in}

\address[1]{School of Mathematical and Statistical Sciences, Indian Institute of Technology Mandi\\
Mandi, Himachal Pradesh, 175005, India}

\begin{abstract}
Can a unified physics-informed learning framework resolve payoff irregularities, capture nonlocal jump dynamics, and accurately price options across diverse market conditions? We propose a payoff-lifted physics-informed deep operator network (PI-DeepONet) that integrates analytical payoff structure into a parameter-conditioned solution operator. Instead of learning the entire pricing solution, the network embeds known payoff characteristics and learns the remaining correction from governing equations without labelled solution data. The framework combines Gaussian error linear unit (GELU) activations, time-sliced trapezoidal quadrature, mixed-precision Adam, and on-device 64-bit floating-point (float64) limited-memory Broyden--Fletcher--Goldfarb--Shanno (L-BFGS) optimization. Experiments on six non-smooth benchmarks involving Merton, Kou, local-volatility, and nonlinear-volatility models yield maximum errors of $1.8 \times 10^{-9}$--$1.2 \times 10^{-8}$, compared with $1.7 \times 10^{-7}$ for a smooth benchmark. Greek mean squared errors remain below $10^{-12}$ on the six non-smooth benchmarks and below $10^{-9}$ overall. Compared with a physics-informed neural network (PINN)~\cite{bansal2026application} reproduced on identical graphics processing unit (GPU) hardware, PI-DeepONet achieves up to $2.1\times$ speedup with less than half the GPU memory consumption. For homogeneous pricing equations, a Black--Scholes lift reduces errors by factors of $8$--$31$, while parameter-conditioned operators provide millisecond-scale inference for unseen market regimes. Furthermore, extending the framework to American puts under the Heston model through a European price lift and complementarity-based loss reduces pricing errors approximately sevenfold relative to a recent coupled-PINN approach. These results establish payoff-aware physics-informed operator learning as a promising framework for accurate, efficient, and reusable option pricing. Code and data are available at \pideeprepo{}.
\end{abstract}


	\date{}
	\maketitle


\section{Introduction}
\label{sec:intro}

Option pricing becomes particularly challenging when financial models must capture realistic market dynamics without compromising computational efficiency. The classical Black--Scholes model \cite{black1973pricing} assumes normally distributed log-returns and constant volatility, whereas observed markets exhibit volatility smiles, skews, and sudden asset price movements. These observations motivated Merton \cite{merton1976option} to introduce compound Poisson jumps with log-normal jump sizes, Heston \cite{heston1993closed} to model variance through a mean-reverting square-root process, and Kou \cite{kou2002jump} to consider double-exponential jumps. While these extensions improve the representation of market behaviour, they introduce additional mathematical challenges: jumps lead to partial integro-differential equations (PIDEs) with nonlocal integral terms, stochastic volatility introduces a second spatial dimension, and American options involve an unknown early-exercise boundary.

Conventional numerical methods have provided effective solutions to these challenges. Penalty methods \cite{zvan1998penalty} accommodate early-exercise constraints, while implicit--explicit finite differences \cite{andersen2000jump,briani2007implicit} treat the jump integral explicitly and diffusion implicitly. Other developments include finite elements \cite{almendral2005numerical}, fitted finite volumes \cite{zhang2008pricing}, operator splitting \cite{ikonen2009operator}, second-order time stepping \cite{kwon2011second}, and radial basis functions \cite{kadalbajoo2016radial}. These methods are accurate and efficient, particularly for low-dimensional problems. However, calibration and risk management often require repeated pricing under varying strikes, volatilities, interest rates, and jump intensities. This raises a practical question: can a computational model learn not only an individual pricing solution but also the relationship between market parameters and option prices?

Neural-network-based solvers offer a complementary perspective. Lagaris et al.\ \cite{lagaris1998artificial} constructed neural trial solutions by combining a prescribed function satisfying the initial and boundary conditions with a trainable correction that preserves them. Physics-informed neural networks (PINNs) \cite{raissi2019physics} generalised this learning framework through residual-based training, commonly using soft penalty terms for the prescribed conditions, while subsequent studies investigated exact constraint enforcement \cite{lu2021physics,sukumar2022exact}. Their continuous solution representation and automatic differentiation make PINNs attractive for computing option prices and Greeks within the same framework. Tanios \cite{tanios2021physics} investigated high-dimensional forward and inverse pricing problems, Bai et al.\ \cite{bai2022application} improved PINN training for Black--Scholes-type equations, Hainaut and Casas \cite{hainaut2024option} considered European options under the Heston model, and Jiang et al.\ \cite{jiang2024lie} incorporated Lie symmetries into financial equations. Further applications include barrier options with varying market parameters \cite{chen2025physics}, standard option pricing \cite{socaciu2025physics}, and physics-informed extreme learning machines for reducing training costs \cite{srinivasan2025towards}. Zhang et al.\ \cite{zhang2025exact} embedded an approximate European price into the neural trial solution for American options under the Black--Scholes model. To accommodate nonlocal jump integrals, Bansal et al.\ \cite{bansal2025weather,bansal2026application} combined numerical quadrature with PINNs for Merton and Kou PIDEs, weather derivatives, and generalised and nonlinear-volatility models. Rohan et al.\ \cite{rohan2026american} further developed coupled PINNs with curriculum learning to approximate American option prices and exercise boundaries under the Heston model. A recent review \cite{yadav2026systematic} provides a broader account of these developments.

Building on these advances, two complementary directions merit further investigation. The first concerns the accurate representation of non-smooth payoffs. In \cite{bansal2026application}, the maximum errors across non-smooth benchmarks remain near $5\times10^{-2}$, with the largest discrepancies concentrated around the strike. The reported sensitivity studies involving quadrature, activation functions, optimisers, sampling, adaptive refinement, and loss weighting motivate a closer examination of the solution representation itself. Since the payoff irregularity is known analytically, incorporating it directly into the trial solution may be more effective than requiring the network to reconstruct it. The second direction concerns reusability across market conditions, as conventional problem-specific PINNs typically require additional training when model parameters change. Together, these observations motivate a learning framework that combines analytical payoff treatment with parameter-dependent solution approximation.

Operator learning provides a natural foundation for such a framework. Following the universal approximation results of Chen and Chen \cite{chen1995universal}, Lu et al.\ \cite{lu2021learning} introduced the deep operator network (DeepONet), in which a branch network encodes the input function and a trunk network represents the evaluation coordinates, with their inner product approximating the operator output. Related architectures, including Fourier neural operators \cite{li2021fourier,kovachki2023neural}, approximate solution operators through trainable integral transformations. Wang et al.\ \cite{wang2021learning} extended DeepONet to a physics-informed setting (PI-DeepONet), enabling operator learning directly from governing equations without paired solution data. Once trained, the operator evaluates new admissible inputs through a forward pass. Recent financial applications include neural operators for pricing and calibration \cite{noguer2025neural} and derivative-informed operator learning for efficient Greek evaluation and hedging \cite{noguer2026derivative}. While operator learning enables reusable predictions, incorporating known payoff irregularities into the learned pricing representation remains an important direction. To the best of our knowledge, this combination has not been systematically investigated on the PIDE benchmarks of \cite{bansal2026application} or the American Heston benchmark of \cite{rohan2026american}.

In this paper, we propose a payoff-lifted physics-informed deep operator network (PI-DeepONet) that brings analytical payoff treatment and operator learning into a unified pricing framework. The central idea is to represent the pricing solution as an analytical lift and a learned correction, allowing the network to focus on the unknown component rather than reconstructing the entire solution. This formulation connects the treatment of strike-localised irregularities with reusable prediction across market parameters without requiring labelled solution data. The main contributions are as follows.
\begin{enumerate}[leftmargin=*,itemsep=1pt,topsep=2pt]
\item \emph{Payoff-lifted PI-DeepONet for option-pricing PIDEs.} The analytical lift incorporates the payoff kink, while the constrained solution representation satisfies the initial and boundary conditions exactly, allowing training through the PIDE residual alone. A time-sliced trapezoidal rule evaluates the jump integral at approximately one twentieth of the point-by-point computational cost.
\item \emph{Comprehensive benchmark evaluation.} All seven problems in \cite{bansal2026application} are examined using identical model parameters, collocation points, and test grids, with PINN~\cite{bansal2026application} reproduced on the same GPU and FDM~\cite{bansal2026application} reproduced applied to every example. Across the non-smooth benchmarks, maximum errors decrease from approximately $5\times10^{-2}$ to $10^{-9}$--$10^{-8}$, removing the observed error concentration near the strike while reducing training time and GPU memory consumption relative to PINN~\cite{bansal2026application} reproduced on identical GPU hardware.
\item \emph{Parameter-conditioned pricing operator.} By encoding $(\sigma,r,\lambda)$ through the branch network, the trained PI-DeepONet evaluates unseen parameter combinations within the prescribed range in milliseconds, without problem-specific retraining.
\item \emph{Extension to American puts under the Heston model.} The European Heston price serves as an analytical lift, while a complementarity loss incorporates the early-exercise constraint. Using a single network without curriculum learning, the formulation reduces pricing errors by approximately a factor of seven at standard benchmark points relative to the coupled-PINN results of \cite{rohan2026american}. Several reference values are also re-examined and corrected for consistent comparison.
\item \emph{Systematic ablation study.} The influence of individual methodological components is examined through comparisons of accuracy, training time, GPU memory, and computational speedup. The progressive development of the framework and the selection of network depth and width are presented in Appendices~\ref{sec:development} and \ref{app:arch}.
\end{enumerate}

The remainder of the paper is organised as follows. Section~\ref{sec:model} introduces the pricing problems and PI-DeepONet architecture, Section~\ref{sec:method} presents the proposed methodology, Section~\ref{sec:numerics} reports the numerical experiments, Section~\ref{sec:discussion} discusses the findings and limitations, and Section~\ref{sec:conclusion} concludes the paper. Appendix~\ref{sec:development} compares the model variants leading to the proposed formulation, while Appendix~\ref{app:arch} details the selection of network depth and width.

\section{Preliminaries}
\label{sec:model}
This section states the two pricing problems treated in the paper, the European option under jump-diffusion and the American put under stochastic volatility, and recalls the physics-informed DeepONet on which our method is built.

\subsection{Jump-diffusion PIDE}
\label{sec:pide}
The pricing problem is set up in four steps: the asset model, the pricing equation in the original variables, a change of variables that gives a forward problem on a fixed interval, and the localisation to a bounded domain.

\paragraph{Step 1: asset model} Under the risk-neutral measure the asset price follows the jump-diffusion \cite{merton1976option,kou2002jump}
\begin{equation}
\label{eq:sde}
\frac{\dd S(\tau)}{S(\tau^-)}=(r-\lambda\kappa)\dd\tau+\sigma\dd W(\tau)+(\eta-1)\dd q(\tau),
\end{equation}
where $\tau$ is calendar time, $r$ the risk-free rate, $\sigma$ the volatility, $W$ a Brownian motion, $q$ a Poisson process with intensity $\lambda$, $\eta>0$ the jump factor and $\kappa=\mathbb E[\eta-1]$ the expected relative jump. The term $-\lambda\kappa$ compensates the jumps, so that the discounted price is a martingale.

\paragraph{Step 2: pricing equation} By the Feynman--Kac argument for jump processes \cite{merton1976option,andersen2000jump}, the value $C(S,\tau)$ of a European option with strike $K$ and maturity $T$ solves the backward PIDE
\begin{equation}
\label{eq:pide-S}
\frac{\partial C}{\partial\tau}+\frac{\sigma^2S^2}{2}\frac{\partial^2C}{\partial S^2}+(r-\lambda\kappa)S\frac{\partial C}{\partial S}-(r+\lambda)C+\lambda\int_0^{\infty}C(S\eta,\tau)f_\eta(\eta)\dd\eta=0,\qquad C(S,T)=\Phi(S),
\end{equation}
with the terminal payoff $\Phi(S)=\max(S-K,0)$ for a call and $\max(K-S,0)$ for a put, and $f_\eta$ the density of $\eta$.

\paragraph{Step 3: change of variables} We set
\begin{equation}
\label{eq:transform}
x=\ln(S/K),\qquad t=T-\tau,\qquad y=\ln(S\eta/K)=x+\ln\eta,\qquad V(x,t)=C(S,\tau)/K .
\end{equation}
With $\partial_\tau=-\partial_t, S\,\partial_S C=K\,\partial_xV, S^2\partial_{SS}C=K(\partial_{xx}V-\partial_xV),$
the diffusion and drift terms of \eqref{eq:pide-S} become
\[
\frac{\sigma^2}{2}V_{xx}+\Big(r-\frac{\sigma^2}{2}-\lambda\kappa\Big)V_x .
\]
Writing $g$ for the density of the log-jump $z=\ln\eta$, the integral becomes
\[
\int_{\R}V(x+z,t)g(z)\dd z=\int_{\R}V(y,t)g(y-x)\dd y .
\]
Dividing by $K$ and changing the sign of the time derivative gives the forward PIDE \cite{briani2007implicit,bansal2026application}
\begin{equation}
\label{eq:pide}
\frac{\partial V}{\partial t}-\frac{\sigma^2}{2}\frac{\partial^2 V}{\partial x^2}-\Big(r-\frac{\sigma^2}{2}-\lambda\kappa\Big)\frac{\partial V}{\partial x}+(r+\lambda)V-\lambda\int_{\R}V(y,t)\,g(y-x)\dd y=F(x,t),
\end{equation}
with $F=0$ for genuine prices. The terminal condition becomes an initial condition, $V(x,0)=\phi(x)$, with
\[
\phi(x)=\max(\mathrm e^{x}-1,0)\ \text{ for a call and }\ \phi(x)=\max(1-\mathrm e^{x},0)\ \text{ for a put.}
\]
The payoff is continuous but its derivative jumps at the strike $x=0$; this kink is the main difficulty for a smooth approximation. For the Merton model the log-jump is normal with mean $\mu_J$ and standard deviation $\sigma_J$,
\begin{gather*}
g(z)=(2\pi\sigma_J^2)^{-1/2}\exp\!\big(-(z-\mu_J)^2/(2\sigma_J^2)\big)\\
\text{and}\quad \kappa=\mathrm e^{\mu_J+\sigma_J^2/2}-1;
\end{gather*}
for the Kou model the log-jump is double exponential, with probability $p_u$ of an upward jump and mean upward and downward jump sizes $1/\eta_1$ and $1/\eta_2$,
\begin{gather*}
g(z)=p_u\eta_1\mathrm e^{-\eta_1 z}\mathbf 1_{z\ge0}+(1-p_u)\eta_2\mathrm e^{\eta_2 z}\mathbf 1_{z<0}\\
\text{and}\quad \kappa=\frac{p_u\eta_1}{\eta_1-1}+\frac{(1-p_u)\eta_2}{\eta_2+1}-1,
\end{gather*}
with $0<p_u<1$, $\eta_1>1$ (so that $\mathbb E[\eta]<\infty$) and $\eta_2>0$. In both cases
\[
g(z)=\mathrm e^{z}f_\eta(\mathrm e^{z}).
\]

\paragraph{Step 4: localisation} As in \cite{cont2005finite,bansal2026application}, the domain is truncated to $\Omega=(x_{\min},x_{\max})=(-1,1)$, the integral in \eqref{eq:pide} is taken over $\Omega$, and Dirichlet data are imposed at both ends:
\begin{equation}
\label{eq:icbc}
V(x,0)=\phi(x),\quad x\in\Omega,\qquad V(x_{\min},t)=h_L(t),\quad V(x_{\max},t)=h_R(t),\quad t\in(0,T].
\end{equation}
For genuine prices $h_L,h_R$ are the asymptotic values of the option,
\begin{align*}
h_L&=0\ \text{ and }\ h_R=\mathrm e^{x_{\max}}-\mathrm e^{-rt} &&\text{for a call,}\\
h_L&=\mathrm e^{-rt}-\mathrm e^{x_{\min}}\ \text{ and }\ h_R=0 &&\text{for a put.}
\end{align*}
They satisfy the compatibility conditions
\[
h_L(0)=\phi(x_{\min})\quad\text{and}\quad h_R(0)=\phi(x_{\max}).
\]
For the test problems of \cite{bansal2026application} a known solution $V^\ast$ is chosen, $F$ is obtained by inserting $V^\ast$ into the left-hand side of \eqref{eq:pide}, and $h_L,h_R$ are the values of $V^\ast$ at the boundary. For the manufactured calls and puts these values coincide with the asymptotic ones above; for the smooth Example~3, $V^\ast=\mathrm e^{x-t}$ and the initial function is $\phi(x)=\mathrm e^{x}$, which has no kink. We also consider the generalised model with $\sigma=\sigma(x,t)$ and the nonlinear model with $\sigma=\sigma(V)$, which are treated in the same way. Problem \eqref{eq:pide}--\eqref{eq:icbc} is the one solved by PINN~\cite{bansal2026application}; Section~\ref{sec:method} solves the same problem with a different representation of $V$.

\subsection{American put under the Heston model}
\label{sec:heston-model}
The second problem replaces the jumps by a random variance and adds the right of early exercise. In the model of Heston \cite{heston1993closed}, the asset and its variance evolve, under the pricing measure, as
\begin{equation}
\label{eq:heston-sde}
\dd S=rS\dd\tau+\sqrt v\,S\dd W_1,\qquad \dd v=\kappa_v(\bar v-v)\dd\tau+\sigma_v\sqrt v\dd W_2,\qquad \dd W_1\dd W_2=\rho\dd\tau,
\end{equation}
where $\kappa_v$ is the speed of mean reversion, $\bar v$ the long-run variance and $\sigma_v$ the volatility of variance; for the parameters used here the Feller condition \cite{feller1951two} $2\kappa_v\bar v>\sigma_v^2$ holds ($1.6>0.81$). The price $P(S,v,\tau)$ of an American put satisfies, in the continuation region, the Heston PDE \cite{rohan2026american}
\[
P_\tau+\tfrac12vS^2P_{SS}+\rho\sigma_v vSP_{Sv}+\tfrac12\sigma_v^2vP_{vv}+rSP_S+\kappa_v(\bar v-v)P_v-rP=0,
\]
together with $P\ge\max(K-S,0)$ everywhere and $P=K-S$ in the exercise region. With $x=\ln(S/K)$, $t=T-\tau$ and $V=P/K$, the relations
\[
SP_S=KV_x,\qquad S^2P_{SS}=K(V_{xx}-V_x)\qquad\text{and}\qquad SP_{Sv}=KV_{xv}
\]
turn this problem into the linear complementarity problem \cite{ikonen2009operator}
\begin{equation}
\label{eq:lcp}
\min\big(V_t-\mathcal A V,\;V-\phi\big)=0,\qquad V(x,v,0)=\phi(x)=\max(1-\mathrm e^{x},0),
\end{equation}

\vspace{-1.8\baselineskip}

\begin{equation}
\label{eq:heston-op}
\mathcal A V=\tfrac12 vV_{xx}+\rho\sigma_v vV_{xv}+\tfrac12\sigma_v^2 vV_{vv}+\big(r-\tfrac12 v\big)V_x+\kappa_v(\bar v-v)V_v-rV.
\end{equation}
The first argument of the minimum is the PDE (active in the continuation region) and the second the early-exercise constraint (active in the exercise region); the minimum is zero in both, which encodes the value-matching and smooth-pasting conditions of \cite{rohan2026american} without tracking the boundary explicitly. The set where $V=\phi$ is the early-exercise region; its boundary $S_f(v,t)$ is unknown and no closed-form solution exists. On the truncated domain $(x_{\min},x_{\max})\times(0,v_{\max})$ we use
\begin{gather*}
V=\phi\ \text{ at }x_{\min}\ \text{(deep in the money, exercise region)},\\
V=U_E\ \text{ at }x_{\max},
\end{gather*}
where $U_E$ is the price of the European put under the same model, since the early-exercise premium has vanished there, and
$\partial_v(V-U_E)=0\ \text{ at }v_{\max};$ at $v=0$ the operator degenerates and no condition is imposed.

\subsection{Physics-informed DeepONet}
\label{sec:pideeponet}
\begin{figure}[pos=htbp]
\centering
\includegraphics[width=0.74\textwidth]{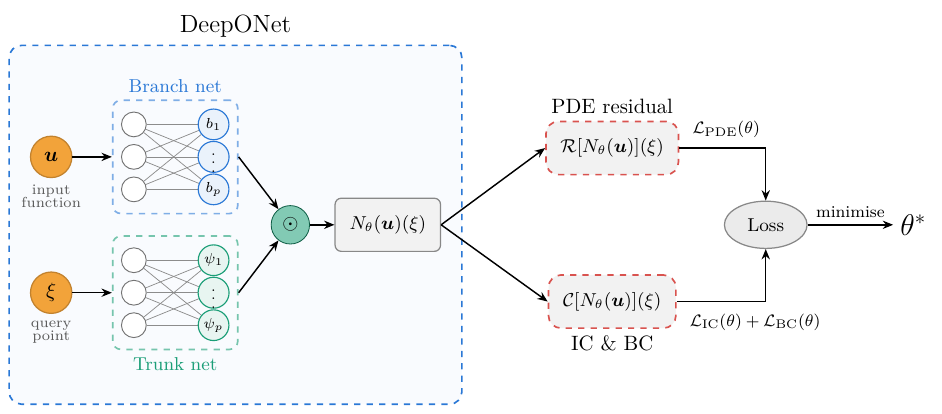}
\caption{Standard physics-informed DeepONet trained on PDE residual $\mathcal{R}$ and boundary mismatch $\mathcal{C}$.}
\label{Figure1}
\end{figure}

Both problems are solved with a physics-informed DeepONet. We recall its standard form here, so that the changes made in Section~\ref{sec:method} can be stated precisely. A DeepONet \cite{chen1995universal,lu2021learning} approximates an operator that maps an input function, sampled at $m$ sensors as $\boldsymbol u\in\R^{m}$, to the solution at a query point $\xi$. The branch network $\mathcal B_{\theta_b}$ returns $\boldsymbol b=\mathcal B_{\theta_b}(\boldsymbol u)\in\R^{p}$, the trunk network $\mathcal T_{\theta_t}$ returns $\boldsymbol\psi=\mathcal T_{\theta_t}(\xi)\in\R^{p}$, so that 
\vspace{-1\baselineskip}
\[N_\theta(\boldsymbol u)(\xi)=p^{-1/2}\sum_{k=1}^{p}b_k\psi_k+b_0\] 
  The physics-informed DeepONet \cite{wang2021learning} (Figure~\ref{Figure1}) uses no input--output pairs: it is trained by minimising the residual of the governing equation, $\mathcal R[N_\theta(\boldsymbol u)](\xi)$, at collocation points together with the mismatch in the initial and boundary conditions, $\mathcal C[N_\theta(\boldsymbol u)](\xi)$, that is $\Lop(\theta)=\Lop_{\mathrm{PDE}}+\Lop_{\mathrm{IC}}+\Lop_{\mathrm{BC}}$. In Section~\ref{sec:method} the input function is the payoff $\phi$, $\xi=(x,t)$ or $(x,v,t)$, $\mathcal R$ contains the jump integral, and the hard constraint removes $\Lop_{\mathrm{IC}}$ and $\Lop_{\mathrm{BC}}$.

\section{Methodology: the physics-informed DeepONet}
\label{sec:method}

\begin{figure}[pos=htbp]
\centering
\includegraphics[width=\textwidth]{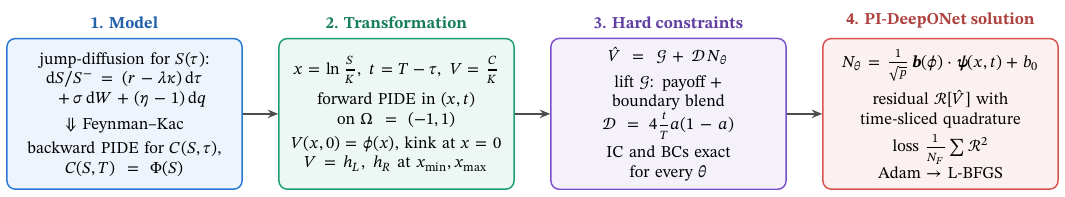}
\caption{Formulation steps from the jump-diffusion asset model to the residual-only PI-DeepONet.}
\label{Figure2}
\end{figure}

\begin{figure}[pos=htbp]
\centering
\includegraphics[width=0.86\textwidth]{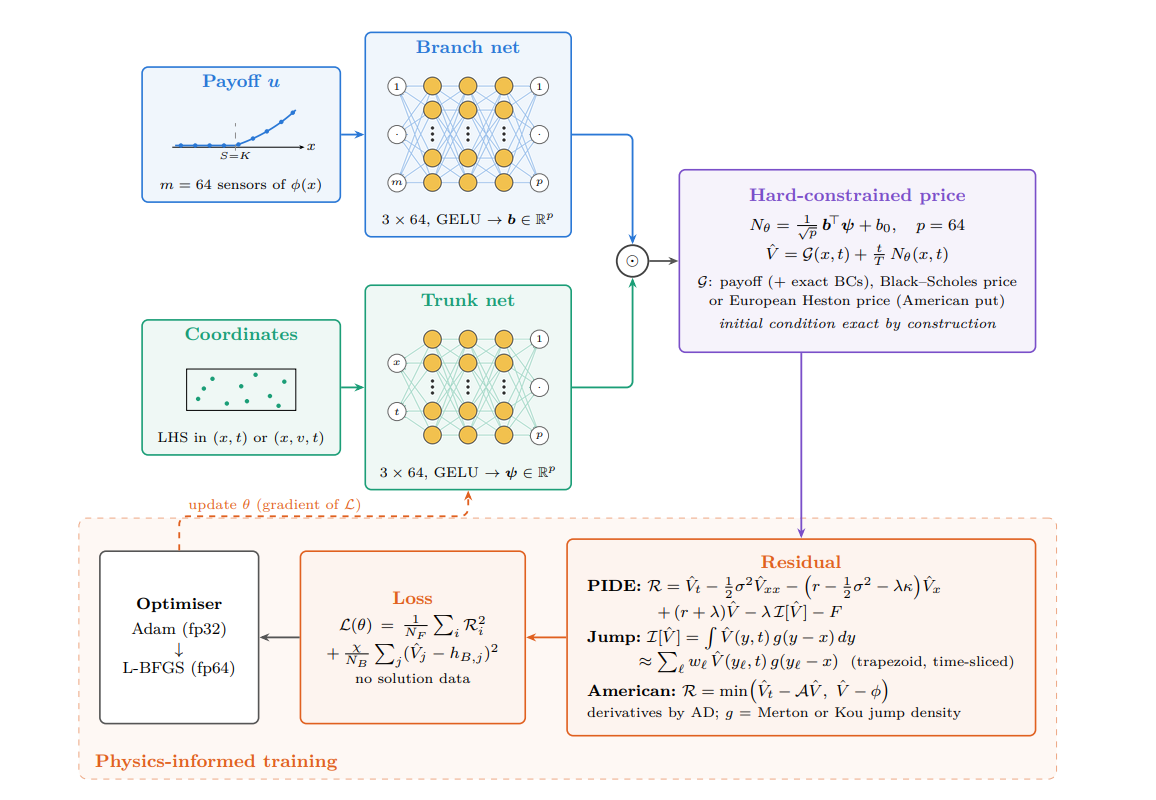}
\caption{Architecture and physics-informed training pipeline of the Proposed Method.}
\label{Figure3}
\end{figure}

The Proposed Method keeps the structure of Figure~\ref{Figure1}, but three parts are changed: the way the network output is turned into a price, the way the jump integral is computed, and the way the network is trained. The complete model is drawn in Figure~\ref{Figure3}. It has six components, described in turn below: the branch network, the trunk network, the operator output, the hard-constrained price, the residual with the time-sliced jump integral, and the two-stage training. The extension to American options is given at the end of the section. Figure~\ref{Figure2} places these components in the whole chain, from the asset model of Section~\ref{sec:pide} to the trained network.

\subsection{Branch network}
The branch network $\mathcal B_{\theta_b}$ reads the contract. The payoff is sampled at $m=64$ equally spaced sensors $\zeta_1,\dots,\zeta_m$ in $\Omega$, which gives the input vector $\boldsymbol u=[\phi(\zeta_1),\dots,\phi(\zeta_m)]^{\top}$, and the network returns $p=64$ coefficients $\boldsymbol b=\mathcal B_{\theta_b}(\boldsymbol u)$. It is a fully connected network with three hidden layers of 64 neurons and GELU activation \cite{hendrycks2016gaussian}. The input $\boldsymbol u$ does not depend on the collocation point, so the branch network is evaluated once per training step and not once per point. This is what makes the operator form cheap: for a single payoff it adds almost nothing to the cost of a PINN, and for a new payoff only $\boldsymbol b$ has to be recomputed.

\subsection{Trunk network}
The trunk network $\mathcal T_{\theta_t}$ reads the point at which the price is wanted: $(x,t)$ for \eqref{eq:pide} and $(x,v,t)$ for \eqref{eq:lcp}. Each coordinate is first mapped linearly to $[-1,1]$. The trunk has the same size as the branch (three hidden layers of 64 GELU neurons) and returns $\boldsymbol\psi(x,t)\in\R^{p}$. All dependence on space and time passes through the trunk, so every derivative that enters the residual, and every Greek computed after training, is a derivative of the trunk output. GELU was preferred to the tanh activation of \cite{bansal2026application} on empirical grounds: with everything else fixed it gave a nine times smaller error (Section~\ref{sec:ablation}).

\subsection{Operator output}
The two networks are combined by a scaled inner product,
\begin{equation}
\label{eq:don}
N_\theta(x,t)=\frac{1}{\sqrt p}\sum_{k=1}^{p}b_k\,\psi_k(x,t)+b_0,
\end{equation}
with $\theta=\{\theta_b,\theta_t,b_0\}$. The factor $1/\sqrt p$ keeps $N_\theta$ of order one at initialisation, whatever the value of $p$. The network has 29\,313 trainable parameters for the PIDE and 29\,377 for the Heston problem, where the trunk has one more input.

\subsection{Hard-constrained price}
\label{sec:ansatz}
This component replaces the penalty treatment of the initial and boundary data in \cite{raissi2019physics,bansal2026application} by an exact one. We first recall how hard constraints are built, then construct the trial function used here and show, step by step, that it satisfies \eqref{eq:icbc} for any network parameters.

\paragraph{Soft and hard constraints} In PINN~\cite{bansal2026application} the network output is the price, $\Vh=N_\theta$, and \eqref{eq:icbc} enters the loss as penalties, $\Lop=\Lop_{\mathrm{PDE}}+\omega_I\Lop_{\mathrm{IC}}+\omega_B\Lop_{\mathrm{BC}}$. The data are then met only approximately, the weights $\omega_I,\omega_B$ have to be balanced against the residual, and the network has to reproduce the kink of $\phi$ with smooth activations. Lagaris et al.\ \cite{lagaris1998artificial} proposed instead a trial function
\begin{equation}
\label{eq:trial}
\Vh(\xi)=\mathcal G(\xi)+\mathcal D(\xi)\,N_\theta(\xi),\qquad \mathcal G=\text{data on }\Sigma,\qquad \mathcal D=0\text{ on }\Sigma,\quad \mathcal D>0\text{ in the interior},
\end{equation}
where $\Sigma$ denotes the portion of $\partial(\Omega\times(0,T])$ on which data are given. Because $\mathcal D$ vanishes on $\Sigma$, $\Vh$ takes the prescribed values there whatever $\theta$ is, and the loss reduces to the residual. Lu et al.\ \cite{lu2021physics} used this idea to impose Dirichlet and periodic conditions in hPINNs, Sukumar and Srivastava \cite{sukumar2022exact} built $\mathcal D$ from approximate distance functions and $\mathcal G$ by transfinite interpolation \cite{gordon1973construction} for general geometries, and Zhang et al.\ \cite{zhang2025exact} imposed the terminal condition of the Black--Scholes--Merton equation exactly for American options. In these works $\mathcal G$ is a smooth extension of the data. The change made here is that $\mathcal G$, which we call the lift, also carries the payoff and its kink.

\paragraph{Step 1: constrained set} For \eqref{eq:pide}--\eqref{eq:icbc} the data are prescribed on
$\Sigma=\{(x,0):x\in\Omega\}\cup\{(x_{\min},t),(x_{\max},t):t\in(0,T]\}$, the initial line and the two lateral sides of the space--time rectangle. With the normalised coordinate $a=(x-x_{\min})/(x_{\max}-x_{\min})\in[0,1]$ the sides are $t=0$, $a=0$ and $a=1$.

\paragraph{Step 2: lift} The lift is the payoff corrected by a linear blend of the boundary mismatch, i.e.\ a transfinite interpolation in $x$ around $\phi$:
\begin{equation}
\label{eq:lift}
\mathcal G(x,t)=\phi(x)+(1-a)\big(h_L(t)-\phi(x_{\min})\big)+a\big(h_R(t)-\phi(x_{\max})\big).
\end{equation}
It satisfies the data on all three sides. At $t=0$ the compatibility conditions $h_L(0)=\phi(x_{\min})$ and $h_R(0)=\phi(x_{\max})$ make both brackets vanish, so $\mathcal G(x,0)=\phi(x)$. At $x=x_{\min}$ ($a=0$), $\mathcal G=\phi(x_{\min})+h_L(t)-\phi(x_{\min})=h_L(t)$, and at $x=x_{\max}$ ($a=1$), $\mathcal G=h_R(t)$.

\paragraph{Step 3: distance factor} The network contribution must vanish on the same three sides. We take the product of the normalised distances to them,
\begin{equation}
\label{eq:dist}
\mathcal D(x,t)=4\,\frac{t}{T}\,a(1-a),
\end{equation}
which is zero for $t=0$, $a=0$ and $a=1$, positive inside, and equal to one at the centre of the far side ($a=\frac12$, $t=T$), so that $N_\theta$ keeps its natural scale.

\paragraph{Step 4: hard-constrained price} Combining \eqref{eq:trial}--\eqref{eq:dist} gives
\begin{equation}
\label{eq:hard}
\Vh(x,t)=\phi(x)+(1-a)\big(h_L(t)-\phi(x_{\min})\big)+a\big(h_R(t)-\phi(x_{\max})\big)+4\,\tfrac{t}{T}\,a(1-a)\,N_\theta(x,t).
\end{equation}
By Steps 2 and 3, $\Vh(x,0)=\phi(x)$, $\Vh(x_{\min},t)=h_L(t)$ and $\Vh(x_{\max},t)=h_R(t)$ for every $\theta$, so \eqref{eq:icbc} holds exactly and the boundary term of the loss is not needed. The exact solution can be written $V=\mathcal G+\mathcal D\,N^\ast$ with $N^\ast=(V-\mathcal G)/\mathcal D$; since $\mathcal G$ contains the corner of $\phi$, $V-\mathcal G$ is the smooth time value of the option for the test problems of \cite{bansal2026application}, and the network only has to learn a smooth function.

\paragraph{Step 5: derivatives of the trial function} The residual needs $\Vh_t$, $\Vh_x$ and $\Vh_{xx}$. With $L=x_{\max}-x_{\min}$, $\mathcal D_t=4a(1-a)/T$, $\mathcal D_x=4t(1-2a)/(TL)$ and $\mathcal D_{xx}=-8t/(TL^2)$,
\begin{equation}
\label{eq:hard-derivs}
\begin{aligned}
\Vh_t&=(1-a)h_L'(t)+a\,h_R'(t)+\mathcal D_t N_\theta+\mathcal D\,\partial_tN_\theta,\\
\Vh_x&=\phi'(x)+\tfrac1L\big(h_R(t)-\phi(x_{\max})-h_L(t)+\phi(x_{\min})\big)+\mathcal D_xN_\theta+\mathcal D\,\partial_xN_\theta,\\
\Vh_{xx}&=\phi''(x)+\mathcal D_{xx}N_\theta+2\mathcal D_x\,\partial_xN_\theta+\mathcal D\,\partial_{xx}N_\theta .
\end{aligned}
\end{equation}
The terms in $\phi'$ and $\phi''$ are known in closed form away from the strike; the strike line $x=0$ has measure zero and no collocation point falls on it. The derivatives of $N_\theta$ are computed by automatic differentiation \cite{baydin2018automatic}. Inserting \eqref{eq:hard-derivs} in \eqref{eq:pide} shows that the network is trained to cancel the residual of the lift, $\mathcal R[\mathcal G]$, which is a known function, rather than to build the price from nothing.

\paragraph{Lifts used in this work} The same form $\Vh=\mathcal G+\mathcal D\,N_\theta$ is used with four choices of $(\mathcal G,\mathcal D)$, listed in Table~\ref{Table1}.
\begin{itemize}[leftmargin=*,itemsep=1pt,topsep=2pt]
\item \emph{Payoff lift with exact boundary conditions}, \eqref{eq:hard}, for the puts and the smooth Example~3.
\item \emph{Payoff lift with boundary conditions in the loss}, $\mathcal G=\phi$ and $\mathcal D=t/T$. For the manufactured calls of \cite{bansal2026application} the time value $\frac12(x+1)(1-\mathrm e^{-rt})$ is linear in $x$, so the lift \eqref{eq:lift} already equals the exact solution and the network would have nothing to learn. For these problems only the initial condition is imposed exactly and the boundary conditions stay in the loss, so that the network still has to learn the time value.
\item \emph{Black--Scholes lift.} For genuine prices ($F=0$) and market data, $\mathcal G$ is the Black--Scholes price with volatility $\sigma$ and $\mathcal D=t/T$. It equals $\phi$ at $t=0$ and is the jump-free part of the price, so the network learns the correction due to the jumps, which vanishes at maturity.
\item \emph{European Heston lift.} For \eqref{eq:lcp}, $\mathcal G=U_E$ is the European Heston put and $\mathcal D=t/T$. It is computed with the Lewis formula \cite{lewis2000option} and the stable form of the characteristic function \cite{albrecher2007little}, with a Black--Scholes control variate so that the quadrature stays accurate as $t\to0$. Because $U_E$ solves the pricing equation, the residual involves only the network part, and the network learns the early-exercise premium.
\end{itemize}

\begin{table}[pos=htbp]
\centering\small\setlength{\tabcolsep}{4pt}
\caption{Trial functions $\Vh=\mathcal G+\mathcal D\,N_\theta$ and the conditions they impose exactly.}
\label{Table1}
\begin{tabular}{@{}llllll@{}}
\toprule
Lift & $\mathcal G$ & $\mathcal D$ & IC & BCs & Used for \\
\midrule
Payoff, exact BCs & \eqref{eq:lift} & $4\frac tT a(1-a)$ & exact & exact & Examples 2, 3, 5 \\
Payoff, soft BCs & $\phi(x)$ & $t/T$ & exact & loss & Examples 1, 4, 6, 7 \\
Black--Scholes & $V_{\mathrm{BS}}(x,t;\sigma)$ & $t/T$ & exact & loss & genuine prices, market data, operator \\
European Heston & $U_E(x,v,t)$ & $t/T$ & exact & loss & American put \\
\midrule
PINN \cite{bansal2026application} & $0$ & $1$ & loss & loss & -- \\
\bottomrule
\end{tabular}
\end{table}

\subsection{Residual and time-sliced jump integral}
\begin{figure}[pos=htbp]
\centering
\includegraphics[width=0.76\textwidth]{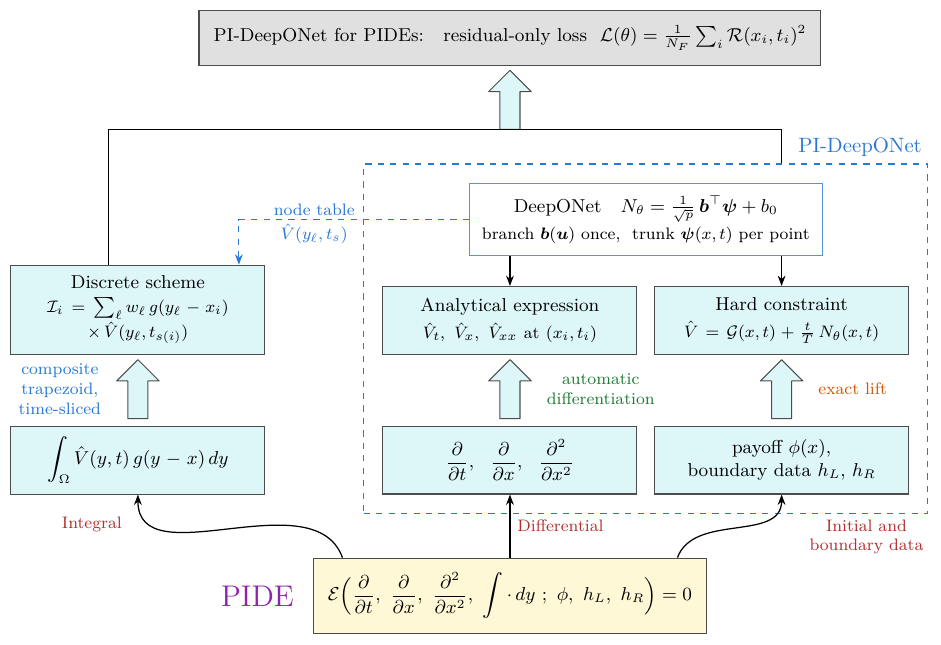}
\caption{PIDE treatment via time-sliced quadrature, automatic differentiation, and exact lift.}
\label{Figure4}
\end{figure}

With the price in the form \eqref{eq:hard}, what remains is to evaluate the residual of \eqref{eq:pide}. The derivatives $\Vh_t$, $\Vh_x$ and $\Vh_{xx}$ are obtained by forward-mode automatic differentiation \cite{baydin2018automatic}. The jump integral cannot be differentiated in this way and is approximated by the composite trapezoidal rule with $n_q=200$ intervals on $\Omega$, the same rule as in \cite{bansal2026application}:
\begin{equation}
\label{eq:quad}
\I[\Vh](x,t)=\int_{\Omega}\Vh(y,t)\,g(y-x)\dd y\approx\sum_{\ell=0}^{n_q}w_\ell\,\Vh(y_\ell,t)\,g(y_\ell-x).
\end{equation}
Applied point by point, \eqref{eq:quad} needs the network at $n_q+1$ nodes for every collocation point, i.e.\ $N_F(n_q+1)$ evaluations per step. We reduce this cost in four steps (Figure~\ref{Figure4}).
\begin{enumerate}[leftmargin=*,itemsep=1pt,topsep=2pt]
\item The collocation times are rounded to $n_s=32$ equally spaced levels $t_s$. The offset of the levels is redrawn every time the points are drawn, so that the levels cover the whole interval during training.
\item The network is evaluated once on the grid $(y_\ell,t_s)$, which gives a node table $\Vh(y_\ell,t_s)$ of size $n_s\times(n_q+1)$.
\item The weights $w_\ell\,g(y_\ell-x_i)$ depend only on the jump density and the points, not on the network, and are formed once for each set of collocation points.
\item The integral at every point is a weighted sum over one row of the node table, $\I_i=\sum_\ell w_\ell\,g(y_\ell-x_i)\,\Vh(y_\ell,t_{s(i)})$, where $s(i)$ is the level of point $i$.
\end{enumerate}
With $N_F=700$ and $n_q=200$ the number of network evaluations per step falls from $1.4\times10^{5}$ to $6.4\times10^{3}$.

The residual of \eqref{eq:pide} is
\begin{equation}
\label{eq:res}
\mathcal R(x,t)=\Vh_t-\tfrac12\sigma^2\Vh_{xx}-\big(r-\tfrac12\sigma^2-\lambda\kappa\big)\Vh_x+(r+\lambda)\Vh-\lambda\I[\Vh]-F,
\end{equation}
and the loss is
\begin{equation}
\label{eq:loss}
\Lop(\theta)=\frac{1}{N_F}\sum_{i=1}^{N_F}\mathcal R(x_i,t_i)^2+\frac{\chi}{N_B}\sum_{j=1}^{N_B}\big(\Vh(x_j,t_j)-h_B(x_j,t_j)\big)^2,
\end{equation}
where $(x_i,t_i)$ are the $N_F$ collocation points, $(x_j,t_j)$ the $N_B$ points on the lateral boundaries $x=x_{\min},x_{\max}$, $h_B$ the boundary data ($h_L$ or $h_R$), and $\chi=0$ when \eqref{eq:hard} is used and $\chi=1$ otherwise. For $\sigma=\sigma(x,t)$ or $\sigma=\sigma(V)$ the coefficient in \eqref{eq:res} is simply evaluated at the point or at $\Vh$; no linearisation is needed. No solution data are used anywhere.

\subsection{Two-stage training and Greeks}
The loss \eqref{eq:loss} is minimised in two stages (Algorithm~\ref{Algorithm1}). In the first, Adam \cite{kingma2015adam} runs for 1000 steps in single precision with learning rate $2\times10^{-3}$; this brings the relative $L_2$ error to about $10^{-5}$ in a few seconds. In the second, the parameters are cast to double precision and refined by L-BFGS \cite{liu1989limited}, compiled together with the loss and run on the GPU, for up to three rounds of 1000 iterations; it stops when the loss no longer decreases. The second stage is the one that brings the error to $10^{-9}$--$10^{-8}$: the same refinement with SciPy's L-BFGS-B on the CPU stops four orders of magnitude earlier (Section~\ref{sec:ablation}). Collocation points are drawn by Latin hypercube sampling (LHS) \cite{mckay1979comparison}, as in \cite{bansal2026application}; residual-based adaptive sampling \cite{wu2023comprehensive} was tested and gave no gain. After training, the Greeks $\Theta=\partial_t\Vh$, $\Delta=\partial_x\Vh$ and $\Gamma=\partial_{xx}\Vh$ come from the same derivatives that enter \eqref{eq:res} and can be evaluated on any grid. As in \cite{bansal2026application}, they are taken with respect to the log-price $x$ and the time to maturity $t$; the Greeks in the original variables follow from \eqref{eq:transform} as $\partial_SC=\mathrm e^{-x}V_x$, $\partial_{SS}C=\mathrm e^{-2x}(V_{xx}-V_x)/K$ and $\partial_\tau C=-KV_t$.

\begin{algorithm}[htbp]
\caption{Training of the PI-DeepONet}
\label{Algorithm1}
\begin{algorithmic}[1]
\STATE Input: model parameters, payoff $\phi$, lift $\mathcal G$, $N_F$, $n_q$, $n_s$, $n_{\mathrm{Adam}}$, $n_{\mathrm{L}}$.
\STATE Sample $N_F$ collocation points by LHS; round their times to $n_s$ levels; set quadrature nodes $y_\ell$ and weights $w_\ell$.
\STATE Initialise $\theta$ (Glorot \cite{glorot2010understanding}); evaluate the branch features $\boldsymbol b=\mathcal B_{\theta_b}(\boldsymbol u)$.
\FOR{$k=1$ to $n_{\mathrm{Adam}}$ (float32)}
\STATE Compute $\Vh$ at the points and at $(y_\ell,t_s)$; form $\I[\Vh]$ by \eqref{eq:quad}, $\mathcal R$ by \eqref{eq:res} and $\Lop$ by \eqref{eq:loss}.
\STATE Update $\theta$ with Adam.
\ENDFOR
\STATE Cast $\theta$ to float64 and run up to $n_{\mathrm{L}}$ L-BFGS iterations on the GPU (stop when the loss stagnates).
\STATE Output: price $\Vh$ and Greeks $\partial_t\Vh,\partial_x\Vh,\partial_{xx}\Vh$ on any grid.
\end{algorithmic}
\end{algorithm}

\subsection{Parametric operator}
\label{sec:param-op}
So far the branch network reads the payoff. It can just as well read the model parameters: if the branch input is replaced by $\boldsymbol\mu=(\sigma,r,\lambda)$, the network represents the map $\boldsymbol\mu\mapsto V(\cdot,\cdot;\boldsymbol\mu)$. The residual \eqref{eq:res} is then sampled jointly in $(x,t,\boldsymbol\mu)$ over a box of parameters, the Black--Scholes lift is evaluated with the sampled $\sigma$, and a single training run covers the whole box. A new parameter set is priced by one forward pass.

\subsection{American put under the Heston model}
\label{sec:american}
Finally, the method is carried over to the American put of Section~\ref{sec:heston-model}. The same network is used with the European Heston lift, and four changes are needed. (i) The residual is the complementarity residual $\mathcal R=\min(\Vh_t-\mathcal A\Vh,\ \Vh-\phi)$, and the term $\overline{(\phi-\Vh)_+^2}$ penalises prices below the payoff. (ii) The trunk inputs $v$ and $t$ are replaced by $\sqrt{v+v_0}$ and $\sqrt t$ (with $v_0=0.005$), which stretches the boundary layers at small variance and near maturity. (iii) Of the 16\,384 collocation points, 60\,\% are placed in the band where the exercise boundary lies and the rest by LHS over the whole domain. (iv) After training the price is taken as $\max(\Vh,\phi)$, and the exercise boundary $S_f(v,t)$ is read off as the largest $S$ at which $\Vh-\phi<10^{-3}$. There is one network and one loss; no second network for the boundary and no curriculum are needed.

\section{Numerical Study}
\label{sec:numerics}
The method of Section~\ref{sec:method} is now applied to the problems of Section~\ref{sec:model}. We begin by repeating all seven examples of \cite{bansal2026application} and comparing against PINN~\cite{bansal2026application}, PINN~\cite{bansal2026application} reproduced, and FDM~\cite{bansal2026application} reproduced. Next we look at which components are responsible for the improvement, and finally we turn to genuine prices, varying parameters, market data and the American put.

\subsection{Set-up}
Each example of \cite{bansal2026application} is repeated with its original parameters (Table~\ref{Table2}) and numbered as Examples~1--7. These are the Merton call, put and smooth problem (Examples~1--3), the Kou call and put (Examples~4--5), and the local- and nonlinear-volatility PIDEs (Examples~6--7). The manufactured solutions are $V=\phi(x)+\frac12(x+1)(1-\mathrm e^{-rt})$ for the calls, $V=\phi(x)+\frac12(1+x-2x^2)(1-\mathrm e^{-rt})$ for the puts and $V=\mathrm e^{x-t}$ for the smooth Example~3. Example~6 takes $\sigma(x,t)=0.15(x+t)$, and Example~7 takes $\sigma(V)=0.15V$ together with the Merton call. Following \cite{bansal2026application}, $F$ is evaluated with the solver's own quadrature, and errors are measured on a uniform $128\times128$ grid of $[-1,1]\times[0,1]$:
\begin{equation*}
\text{Max error}=\max_{i,j}|V_{ij}-\Vh_{ij}|,\qquad \text{MSE}=\frac{1}{128^2}\sum_{i,j}(V_{ij}-\Vh_{ij})^2,\qquad \text{Relative }L_2\text{ error}=\frac{\|V-\Vh\|_2}{\|V\|_2}.
\end{equation*}
In these expressions $V_{ij}=V(x_i,t_j)$ and $\Vh_{ij}=\Vh(x_i,t_j)$ denote the exact and predicted prices at the $128\times128$ test points, and $\|\cdot\|_2$ is the Euclidean norm taken over all test points.

\begin{table}[pos=htbp]
\centering\small
\caption{Model parameters and training settings.}
\label{Table2}
\begin{tabular}{@{}lp{0.72\textwidth}@{}}
\toprule
Item & Value \\
\midrule
Merton \cite{bansal2026application} & $\sigma=0.15$, $r=0.05$, $\lambda=0.1$, $\mu_J=-0.9$, $\sigma_J=0.45$, $T=1$, $\Omega=(-1,1)$ \\
Kou \cite{bansal2026application} & $\sigma=0.15$, $r=0.05$, $\lambda=0.1$, $p_u=0.3445$, $\eta_1=3.0465$, $\eta_2=3.0775$, $T=1$, $\Omega=(-1,1)$ \\
Heston \cite{rohan2026american} & $K=10$, $T=0.25$, $r=0.1$, $\kappa_v=5$, $\bar v=0.16$, $\sigma_v=0.9$, $\rho=0.1$; computational domain $x\in(-1.5,1)$, $v\in(0,1.5)$ \\
Points (PIDE) & $N_F=700$ interior, 100 initial and 100 per boundary (as in \cite{bansal2026application}); $n_q=200$, $n_s=32$ \\
Training (PIDE) & Adam, 1000 steps, learning rate $2\times10^{-3}$; then up to $3\times1000$ L-BFGS iterations \\
Points / training (Heston) & 16\,384 interior points (60\,\% near the exercise region), 1024 boundary points; Adam $10^4$ steps, resampled every 500; L-BFGS $3\times1000$ \\
PINN of \cite{bansal2026application} & 6 hidden layers of 20 neurons, tanh, L-BFGS, soft initial and boundary conditions \\
Hardware & JAX \cite{jax2018github}; one dedicated NVIDIA Tesla T4 GPU per network; FDM on one CPU core \\
\bottomrule
\end{tabular}
\end{table}

Throughout the paper, the PI-DeepONet of Section~\ref{sec:method} is referred to as the Proposed Method. We refer to the published baseline of \cite{bansal2026application} (run on a CPU) as PINN~\cite{bansal2026application}, our faithful JAX reproduction on the same GPU as PINN~\cite{bansal2026application} reproduced, and our CPU implementation of its finite-difference scheme as FDM~\cite{bansal2026application} reproduced. PINN~\cite{bansal2026application} reproduced matches the reported errors of PINN~\cite{bansal2026application} within the seed-to-seed spread, so the differences seen below come from the method and not from the implementation. Published CPU times from \cite{bansal2026application} are stated for information only and are not compared directly against GPU times; all runtime and memory comparisons are made strictly between PINN~\cite{bansal2026application} reproduced and the Proposed Method on identical GPU hardware. The results for the Proposed Method are averages over five seeds.

\begin{remark}[Finite differences and the strike]
\label{rem:fdm}
For the manufactured call and put solutions, the payoff kink at $x=0$ stays in place for all $t>0$, while $F$ is constructed pointwise. In the distributional sense they therefore solve \eqref{eq:pide} with an extra point source $-\frac12\sigma^2J(t)\delta(x)$, where $J$ denotes the jump of $V_x$ at $x=0$. With the given $F$, FDM~\cite{bansal2026application} reproduced converges to the smooth solution of the stated problem, and this solution differs from the manufactured $V$ by $3$--$6\times10^{-2}$ even on a $512\times512$ grid (Examples~1, 2 and 4--6). This is also the level at which PINN~\cite{bansal2026application} stops. If the point source is added at the strike node, the scheme converges to $V$ at first order. Because the lift \eqref{eq:lift} already contains the kink, the Proposed Method requires no such correction.
\end{remark}

\subsection{Overview of the results}
\label{sec:overview}
Tables~\ref{Table3} and~\ref{TableCost} gather the final errors, training times, and per-step GPU working memory for all seven problems. On the six problems with a kinked payoff, PINN~\cite{bansal2026application} and PINN~\cite{bansal2026application} reproduced end with maximum errors between $\e{3.8}{3}$ and $\e{5.6}{2}$. On the same problems the Proposed Method ends between $\e{1.8}{9}$ and $\e{1.2}{8}$, which makes the maximum error smaller by six to seven orders of magnitude and the MSE smaller by eleven to fourteen orders. Once the strike source of Remark~\ref{rem:fdm} is included, FDM~\cite{bansal2026application} reproduced reaches $\e{1.9}{3}$--$\e{1.1}{2}$ on a $128\times128$ grid. On the same GPU, the Proposed Method trains in 60--65\,s, compared with 91--131\,s for PINN~\cite{bansal2026application} reproduced across the six non-smooth benchmarks. The times reported for PINN~\cite{bansal2026application} (1613--3739\,s) were obtained on a CPU with different code and are included only for information without direct comparison against GPU times. The subsections that follow treat the examples in the order used in \cite{bansal2026application}; each figure has the same panels as the matching figure there, with PINN~\cite{bansal2026application} reproduced added so that the two can be compared directly.

\begin{table}[pos=htbp]
\centering\small\setlength{\tabcolsep}{3.5pt}
\caption{Final errors on the $128\times128$ test grid comparing PINN~\cite{bansal2026application}, PINN~\cite{bansal2026application} reproduced, FDM~\cite{bansal2026application} reproduced (Remark~\ref{rem:fdm}), and the Proposed Method (5-seed mean).}
\label{Table3}
\resizebox{\textwidth}{!}{%
\begin{tabular}{@{}l cccc ccc@{}}
\toprule
 & \multicolumn{4}{c}{Max error} & \multicolumn{3}{c}{MSE} \\
\cmidrule(lr){2-5}\cmidrule(l){6-8}
Problem & PINN~\cite{bansal2026application} & \shortstack{PINN~\cite{bansal2026application}\\Reproduced} & \shortstack{FDM~\cite{bansal2026application}\\Reproduced} & \shortstack{Proposed\\Method} & PINN~\cite{bansal2026application} & \shortstack{PINN~\cite{bansal2026application}\\Reproduced} & \shortstack{Proposed\\Method} \\
\midrule
Example~1 Merton call & \e{4.9}{2} & \e{5.4}{2} & \e{4.0}{3} & \textbf{\e{1.2}{8}} & \e{5.9}{5} & \e{6.9}{5} & \textbf{\e{1.4}{17}} \\
Example~2 Merton put & \e{5.3}{2} & \e{5.4}{2} & \e{3.9}{3} & \textbf{\e{1.8}{9}} & \e{6.5}{5} & \e{6.6}{5} & \textbf{\e{3.7}{19}} \\
Example~3 smooth$^{a}$ & \e{9.3}{5} & \e{7.1}{5} & \e{2.3}{3} & \textbf{\e{1.7}{7}} & \e{2.0}{9} & \e{8.3}{10} & \textbf{\e{2.9}{15}} \\
Example~4 Kou call & \e{5.1}{2} & \e{5.4}{2} & \e{2.0}{3} & \textbf{\e{9.3}{9}} & \e{8.6}{5} & \e{7.0}{5} & \textbf{\e{9.1}{18}} \\
Example~5 Kou put & \e{5.1}{2} & \e{5.6}{2} & \e{1.9}{3} & \textbf{\e{2.9}{9}} & \e{5.1}{5} & \e{7.0}{5} & \textbf{\e{1.7}{18}} \\
Example~6, $\sigma(x,t)$ & \e{2.7}{2} & \e{3.4}{2} & \e{7.9}{3} & \textbf{\e{9.5}{9}} & \e{1.4}{5} & \e{9.4}{6} & \textbf{\e{7.8}{18}} \\
Example~7, $\sigma(V)$ & \e{3.8}{3} & \e{6.3}{3} & \e{1.1}{2} & \textbf{\e{9.4}{9}} & \e{6.7}{7} & \e{6.3}{7} & \textbf{\e{7.8}{18}} \\
\bottomrule
\end{tabular}}
\par\smallskip\parbox{\linewidth}{\footnotesize $^{a}$Setting of Table~4 in \cite{bansal2026application} ($N_F=200$, 50 initial and 50 boundary points, 20 quadrature intervals); PINN~\cite{bansal2026application} and PINN~\cite{bansal2026application} reproduced use the $2\times20$ architecture; FDM~\cite{bansal2026application} reproduced uses the plain scheme (no kink).}
\end{table}

\begin{table}[pos=htbp]
\centering\small\setlength{\tabcolsep}{3.5pt}
\caption{Training time and per-step XLA float64 GPU memory on Examples~1--7 (one T4 GPU; Proposed Method: 5-seed mean). Bold marks lower GPU cost.}
\label{TableCost}
\resizebox{\textwidth}{!}{%
\begin{tabular}{@{}l ccc cc@{}}
\toprule
 & \multicolumn{3}{c}{Training time (s)} & \multicolumn{2}{c}{GPU memory (MB)} \\
\cmidrule(lr){2-4}\cmidrule(l){5-6}
Problem & \shortstack{PINN~\cite{bansal2026application}\\(CPU)} & \shortstack{PINN~\cite{bansal2026application}\\Reproduced (GPU)} & \shortstack{Proposed Method\\(GPU)} & \shortstack{PINN~\cite{bansal2026application}\\Reproduced} & \shortstack{Proposed\\Method} \\
\midrule
Example~1 Merton call & 1649 & 91 & \textbf{65} & 159.0 & \textbf{56.2} \\
Example~2 Merton put & 1672 & 131 & \textbf{62} & 159.0 & \textbf{63.5} \\
Example~3 smooth$^{a}$ & 284 & \textbf{19} & 58 & -- & -- \\
Example~4 Kou call & 3545 & 128 & \textbf{64} & 157.9 & \textbf{56.2} \\
Example~5 Kou put & 3739 & 115 & \textbf{60} & 157.9 & \textbf{63.5} \\
Example~6, $\sigma(x,t)$ & 1613 & 120 & \textbf{64} & 159.0 & \textbf{56.2} \\
Example~7, $\sigma(V)$ & 2509 & 96 & \textbf{62} & 159.0 & \textbf{56.2} \\
\bottomrule
\end{tabular}}
\par\smallskip\parbox{\linewidth}{\footnotesize $^{a}$Reduced Table~4 setting of \cite{bansal2026application} ($N_F=200$, $n_q=20$, $2\times20$ PINN); per-step GPU memory is reported for the full $N_F=700$, $n_q=200$ benchmarks.}
\end{table}

\subsection{Choice of the components}
\label{sec:design}
The Proposed Method was arrived at in five steps, where each step modified one component of the preceding model, and all five models were compared on Examples~1--5, on two genuine pricing problems and as a parametric operator (Appendix~\ref{sec:development}). A DeepONet trained on FDM data, as well as physics-informed DeepONets with tanh, with GELU and with residual-adaptive sampling, all stop at a maximum error of about $5\times10^{-2}$ on the kinked examples, which is the level of PINN~\cite{bansal2026application}. It is the addition of the payoff lift that removes the error ridge at the strike and brings the error down to $10^{-9}$--$10^{-8}$. The depth and width of the branch and trunk networks were selected using the study in Appendix~\ref{app:arch}: changing the network size shifts the error by less than two orders of magnitude, and $3\times64$ is retained as the default since it is accurate and trains faster than PINN~\cite{bansal2026application} reproduced on the same GPU. The remainder of this section compares the Proposed Method with PINN~\cite{bansal2026application}, PINN~\cite{bansal2026application} reproduced, and FDM~\cite{bansal2026application} reproduced.

\subsection{Merton model}
\label{sec:merton}
We start with the Merton model. Its normal log-jumps give a smooth jump density, so the payoff kink is the only non-smooth feature of the problem.

\subsubsection{Example 1: European call}
For the call, the payoff lift $\mathcal G=\phi$ is used and the boundary conditions remain in the loss (Section~\ref{sec:ansatz}). Averaged over five seeds, the Proposed Method attains a maximum error of $\e{1.2}{8}\pm\e{0.4}{8}$ and an MSE of $\e{1.4}{17}$ in 65\,s on a T4 GPU. PINN~\cite{bansal2026application} is reported with $\e{4.9}{2}$ and $\e{5.9}{5}$ (1649\,s on a CPU), and PINN~\cite{bansal2026application} reproduced gives $\e{5.4}{2}$ in 91\,s on the same GPU.

\begin{figure}[pos=htbp]
\centering
\includegraphics[width=\textwidth]{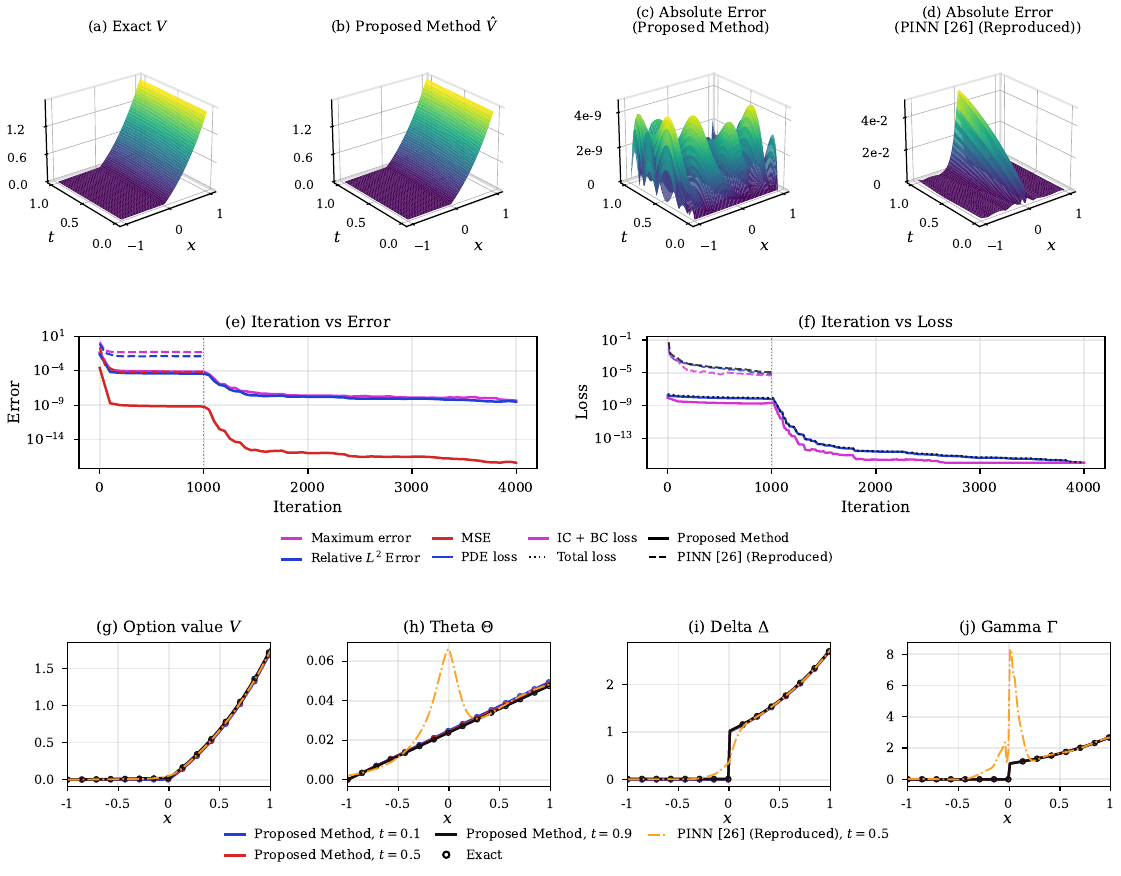}
\caption{Example~1 (Merton call): prices, errors, and Greeks vs.\ PINN~\cite{bansal2026application} reproduced.}
\label{Figure5}
\end{figure}

Figure~\ref{Figure5} shows that the two methods differ in the shape of the error as well as in its magnitude. The PINN~\cite{bansal2026application} reproduced error (panel d) forms a ridge along the strike that grows with $t$, the same pattern as in Figure~5 of \cite{bansal2026application}. Within the band $|x|\le0.1$ it equals $\e{5.5}{2}$, and outside the band it equals $\e{2.8}{2}$. Placing half of the collocation points near $x=0$ in PINN~\cite{bansal2026application} reproduced reduces the peak only to $\e{5.0}{2}$. The error of the Proposed Method (panel c) shows no ridge: it is $\e{5.6}{9}$ near the strike and $\e{1.6}{8}$ elsewhere, i.e.\ slightly larger away from the kink than at it. The training curves (panels e--f) show how each method reaches its result. Adam alone brings the Proposed Method to a relative $L_2$ error of about $10^{-5}$, and the L-BFGS stage then reduces it by a further three to four orders. PINN~\cite{bansal2026application} reproduced flattens out at $10^{-2}$ within the first few hundred iterations and shows no later improvement. Panels (g)--(j) explain why. The exact $\Delta$ jumps at the strike and $\Gamma$ has a step there. PINN~\cite{bansal2026application} reproduced replaces the jump with a smooth ramp, which produces a spike in $\Gamma$ of height about eight along with a bump in $\Theta$. The Proposed Method follows the jump, since the jump is contained in the lift. The Greek MSEs (Table~\ref{Table5}) are $\e{1.6}{15}$ for $\Delta$, $\e{2.4}{13}$ for $\Gamma$ and $\e{3.9}{16}$ for $\Theta$, compared with $\e{1.1}{2}$, 2.2 and $\e{1.6}{4}$ for PINN~\cite{bansal2026application} reproduced. Under the matched settings of Appendix~\ref{sec:development}, the soft-loss PI-DeepONets also stop at $5.1$--$\e{5.2}{2}$ on this example, so the operator form by itself is insufficient; it is the lift that removes the error.

\subsubsection{Example 2: European put}
\begin{figure}[pos=htbp]
\centering
\includegraphics[width=\textwidth]{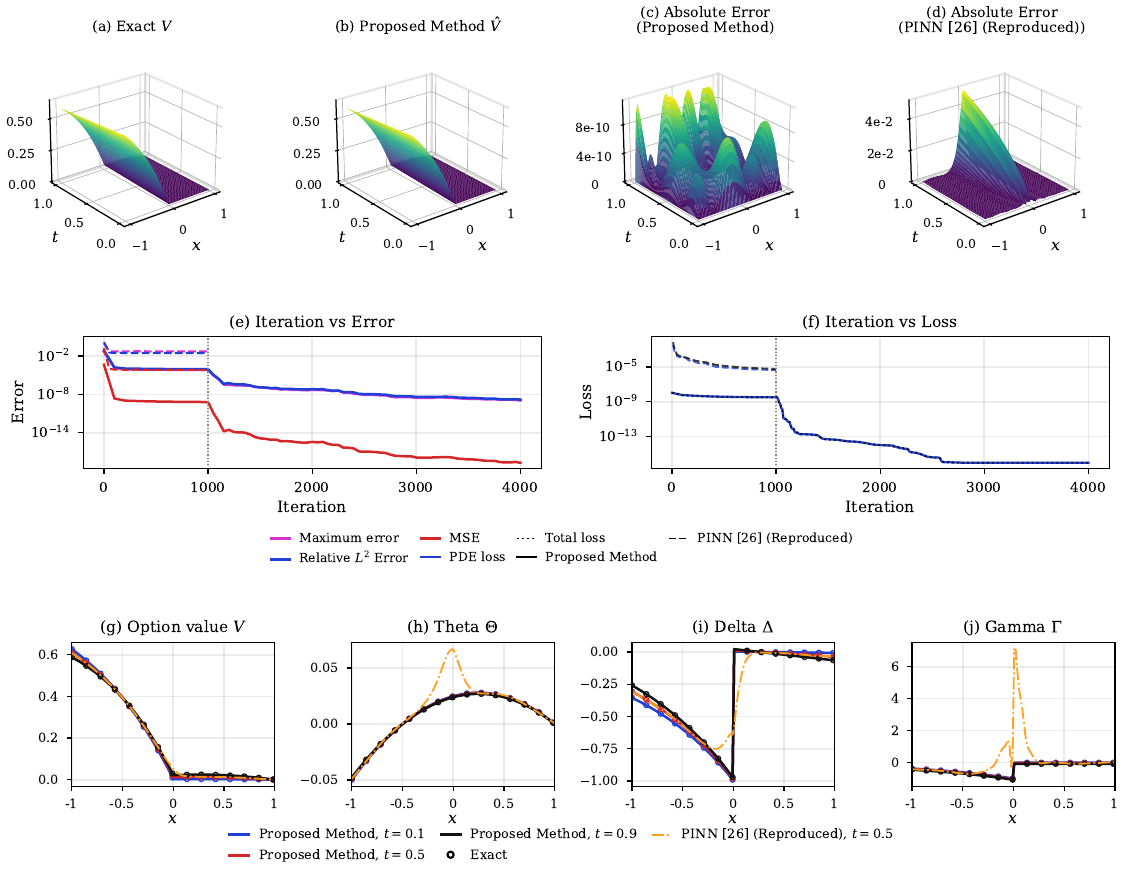}
\caption{Example~2 (Merton put): prices, errors, and Greeks vs.\ PINN~\cite{bansal2026application} reproduced.}
\label{Figure6}
\end{figure}

For the put, the exact boundary conditions \eqref{eq:hard} are built into the price, and the loss therefore consists only of the PIDE residual. The maximum error is $\e{1.8}{9}\pm\e{0.8}{9}$ (MSE $\e{3.7}{19}$, 62\,s on a T4 GPU), whereas PINN~\cite{bansal2026application} is reported with $\e{5.3}{2}$ (1672\,s on a CPU) and PINN~\cite{bansal2026application} reproduced gives $\e{5.4}{2}$. Figure~\ref{Figure6} repeats what was seen for the call. The PINN~\cite{bansal2026application} reproduced error is concentrated at the strike ($\e{5.4}{2}$ for $|x|\le0.1$, $\e{2.8}{2}$ elsewhere), while the Proposed Method has $\e{1.0}{9}$ near the strike and $\e{1.9}{9}$ away from it. The put is about six times more accurate than the call. We attribute this to the exact boundary conditions: the optimiser only has one term to minimise and need not trade off the boundary error against the residual. The Greek MSEs are $\e{4.5}{17}$, $\e{1.2}{14}$ and $\e{1.6}{17}$.

\subsubsection{Example 3: smooth solution and comparison with finite differences}
\begin{figure}[pos=htbp]
\centering
\includegraphics[width=\textwidth]{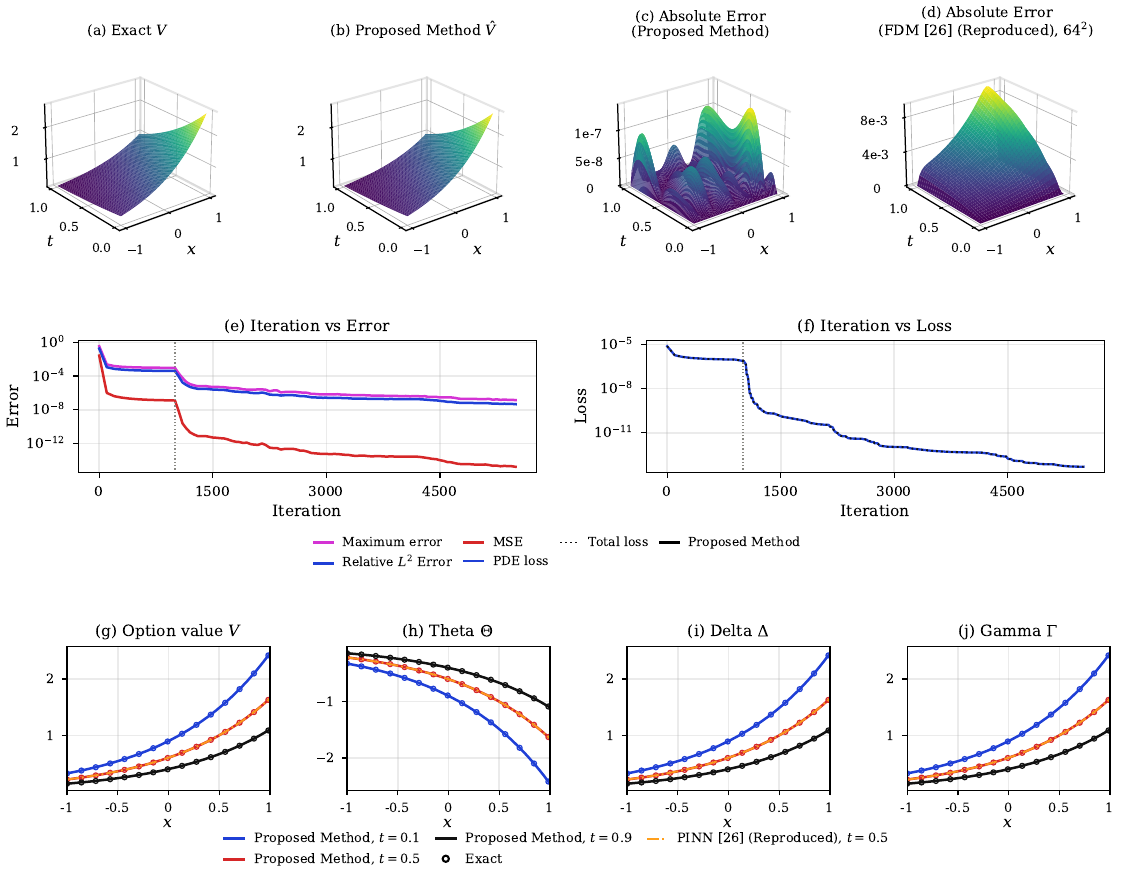}
\caption{Example~3 (smooth): prices, errors, and Greeks vs.\ FDM~\cite{bansal2026application} reproduced ($64^2$).}
\label{Figure7}
\end{figure}

Example~3 has the smooth solution $V=\mathrm e^{x-t}$. It is the one example in which \cite{bansal2026application} compares PINN~\cite{bansal2026application} with the FDM (its Table~4), and PINN~\cite{bansal2026application} performs well here, with errors close to $10^{-4}$. Table~\ref{Table4} repeats this comparison. Our FDM~\cite{bansal2026application} reproduced errors match the reported ones on the $128\times128$ grid and are smaller on the finest grid, while PINN~\cite{bansal2026application} reproduced is slightly more accurate than reported for the best $2\times20$ architecture. Using the same 200 collocation points and 20 quadrature intervals, the Proposed Method attains a maximum error of $\e{1.7}{7}$, which is 560 times lower than the best PINN~\cite{bansal2026application} reported in Table~4 of \cite{bansal2026application} and 1000 times lower than the $512\times512$ FDM~\cite{bansal2026application} reproduced. In Figure~\ref{Figure7}, the FDM~\cite{bansal2026application} reproduced error (panel d) increases with $t$ and is largest near $x=1$, where the solution takes its largest values, whereas the error of the Proposed Method is spread evenly over the domain. Example~3 thus shows that the improvement does not come only from the handling of the kink: even for a smooth solution, the operator network with double-precision L-BFGS is more accurate than PINN~\cite{bansal2026application}. The development study is consistent with this: on this problem every physics-informed variant reaches $2.5$--$\e{8.4}{7}$ and the lift makes no significant difference, since there is no kink to remove.

\begin{figure}[pos=htbp]
\centering
\includegraphics[width=\textwidth]{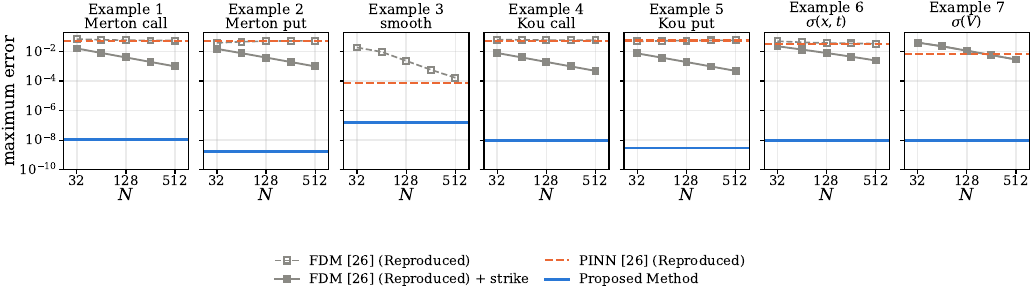}
\caption{FDM~\cite{bansal2026application} reproduced convergence vs.\ PINN~\cite{bansal2026application} reproduced and Proposed Method.}
\label{Figure8}
\end{figure}

Figure~\ref{Figure8} displays the convergence of FDM~\cite{bansal2026application} reproduced on every example. With the given $F$, the scheme stalls at the level of PINN~\cite{bansal2026application} reproduced on all kinked problems (Remark~\ref{rem:fdm}). With the strike source it converges at first order, but it would require about $10^{4}$ times more grid points per direction to match the error of the Proposed Method.

\begin{table}[pos=htbp]
\centering\small\setlength{\tabcolsep}{4pt}
\caption{Example~3: FDM~\cite{bansal2026application} and PINN~\cite{bansal2026application} architectures reported in \cite{bansal2026application} (CPU) alongside FDM~\cite{bansal2026application} reproduced (CPU), PINN~\cite{bansal2026application} reproduced (T4 GPU), and the Proposed Method ($3\times64$, T4 GPU). CPU and GPU runtimes are listed for information only.}
\label{Table4}
\begin{tabular}{@{}llccr ccr@{}}
\toprule
 & & \multicolumn{3}{c}{Reported in \cite{bansal2026application}} & \multicolumn{3}{c}{Reproduced and Proposed Method} \\
\cmidrule(lr){3-5}\cmidrule(l){6-8}
Method & Grid / arch. & Max error & MSE & Time (s) & Max error & MSE & Time (s) \\
\midrule
FDM~\cite{bansal2026application} & $64\times64$ & \e{4.8}{3} & \e{4.0}{6} & 5 & \e{9.4}{3} & \e{1.4}{5} & 0.3 \\
 & $128\times128$ & \e{2.4}{3} & \e{9.9}{7} & 20 & \e{2.3}{3} & \e{8.7}{7} & 0.4 \\
 & $512\times512$ & \e{5.8}{4} & \e{6.2}{8} & 454 & \e{1.7}{4} & \e{4.5}{9} & 7.2 \\
PINN~\cite{bansal2026application} & $2\times20$ (best) & \e{9.3}{5} & \e{2.0}{9} & 284 & \e{7.1}{5} & \e{8.3}{10} & 19 \\
 & $4\times10$ & \e{1.5}{4} & \e{1.7}{9} & 348 & \e{1.7}{4} & \e{4.9}{9} & 13 \\
Proposed Method & $3\times64$ & -- & -- & -- & \textbf{\e{1.7}{7}} & \textbf{\e{2.9}{15}} & 58 \\
\bottomrule
\end{tabular}
\end{table}

\subsection{Kou model}
\label{sec:kou}
The Kou model keeps the same equation but replaces the jump density with an asymmetric double exponential, which is itself non-smooth at zero. It therefore examines whether the quadrature and the lift still work when the integral kernel has a corner.

\subsubsection{Example 4: European call}
\begin{figure}[pos=htbp]
\centering
\includegraphics[width=\textwidth]{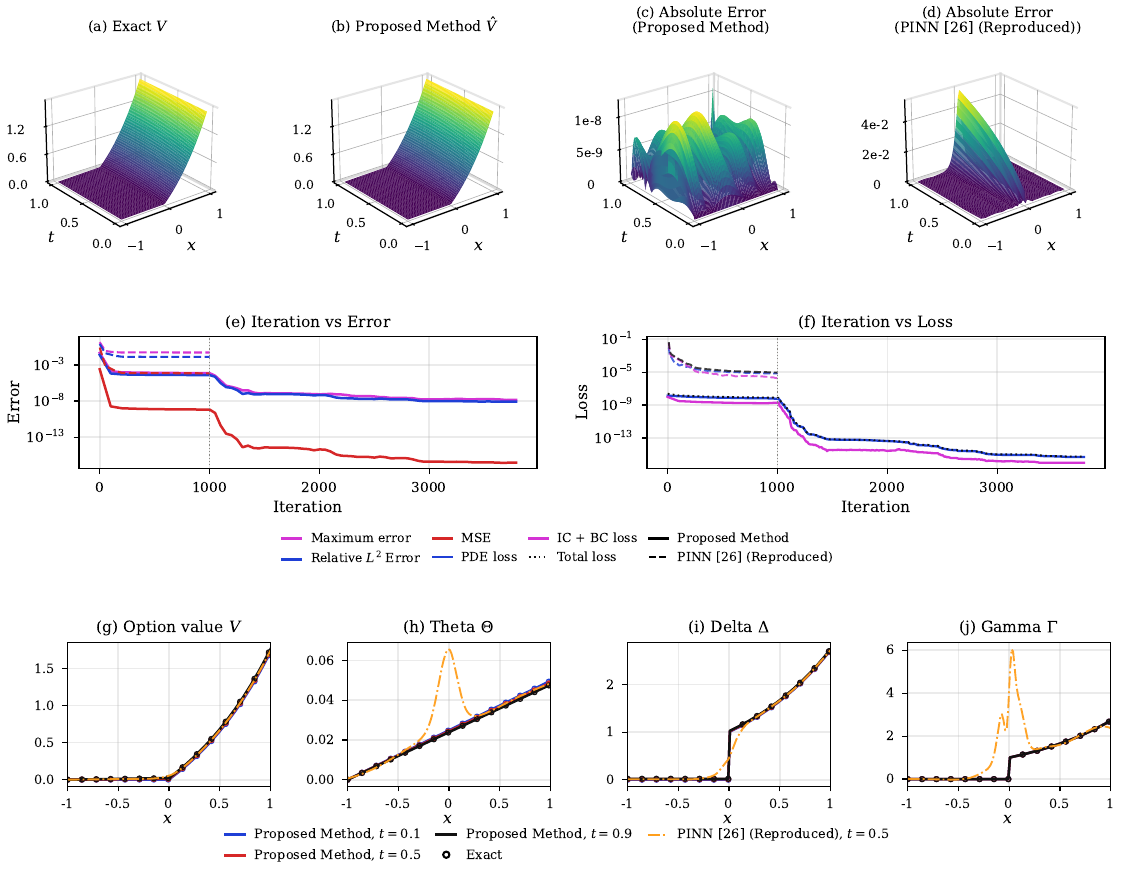}
\caption{Example~4 (Kou call): prices, errors, and Greeks vs.\ PINN~\cite{bansal2026application} reproduced.}
\label{Figure9}
\end{figure}

The double-exponential density of the Kou model has a corner at zero, yet the trapezoidal rule \eqref{eq:quad} is applied without any change. The maximum error is $\e{9.3}{9}\pm\e{5.2}{9}$ (MSE $\e{9.1}{18}$, 64\,s on a T4 GPU), whereas PINN~\cite{bansal2026application} is reported with $\e{5.1}{2}$ (3545\,s on a CPU) and PINN~\cite{bansal2026application} reproduced gives $\e{5.4}{2}$ (128\,s on the same GPU). Figure~\ref{Figure9} is almost a copy of Figure~\ref{Figure5}. The PINN~\cite{bansal2026application} reproduced error is largest at the strike ($\e{5.6}{2}$ for $|x|\le0.1$, $\e{2.5}{2}$ elsewhere), while the Proposed Method has $\e{7.2}{9}$ near the strike and $\e{1.3}{8}$ elsewhere. The Greek MSEs are $\e{1.7}{15}$, $\e{2.4}{13}$ and $\e{3.8}{16}$. Switching from log-normal to double-exponential jumps therefore leaves both methods at the same level as before. PINN~\cite{bansal2026application} is limited by the payoff and not by the jump law.

\subsubsection{Example 5: European put}
\begin{figure}[pos=htbp]
\centering
\includegraphics[width=\textwidth]{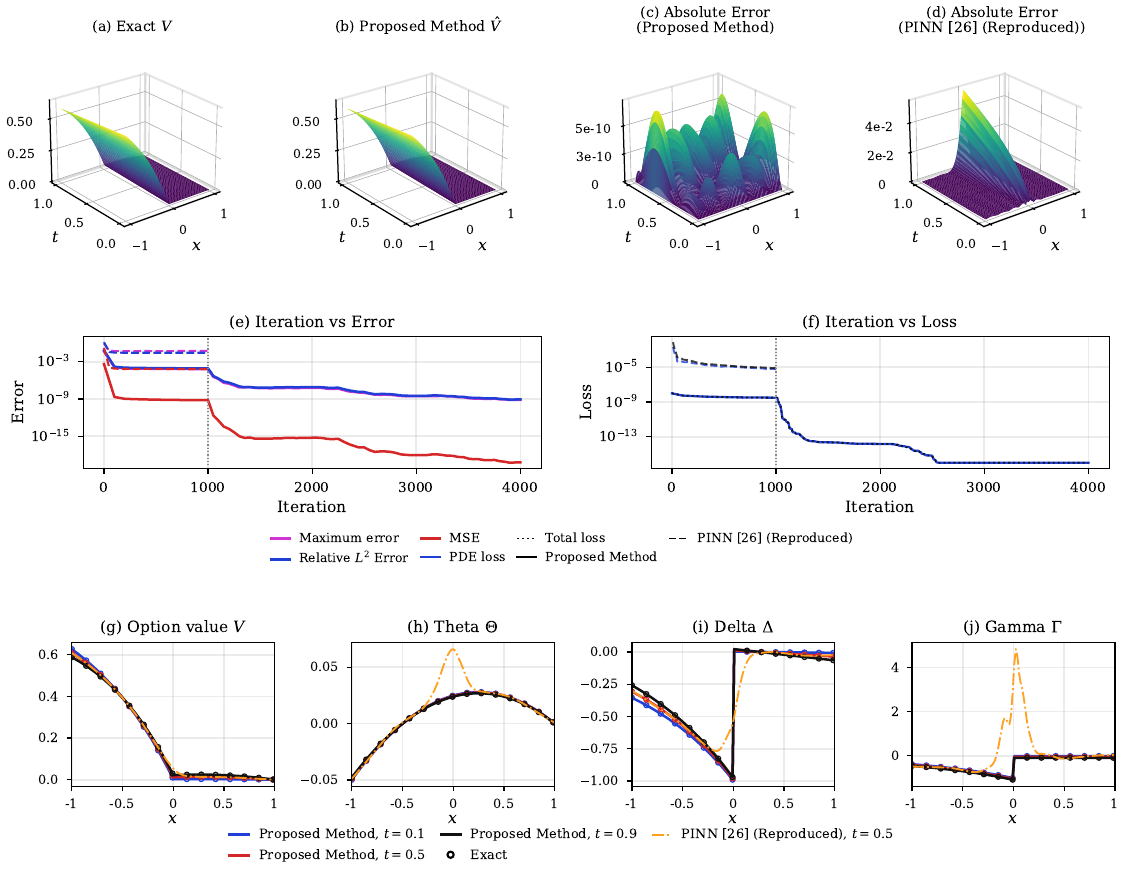}
\caption{Example~5 (Kou put): prices, errors, and Greeks vs.\ PINN~\cite{bansal2026application} reproduced.}
\label{Figure10}
\end{figure}

Example~5 is the problem for which \cite{bansal2026application} reports the Greeks (its Table~8 and Figure~18), and we also use it for the ablation study in Section~\ref{sec:ablation}. The maximum error is $\e{2.9}{9}\pm\e{2.6}{9}$ (MSE $\e{1.7}{18}$, 60\,s on a T4 GPU), while PINN~\cite{bansal2026application} has $\e{5.1}{2}$ as reported (3739\,s on a CPU) and PINN~\cite{bansal2026application} reproduced gives $\e{5.6}{2}$ (Figure~\ref{Figure10}). Near the strike the error is only $\e{3.0}{10}$. Table~\ref{Table5} gives the Greek MSEs for all examples using PINN~\cite{bansal2026application} reproduced alongside the values reported in Table~8 of \cite{bansal2026application}. For Example~5, the Gamma MSE drops from $\e{8.1}{1}$ (PINN~\cite{bansal2026application}; $1.8$ for PINN~\cite{bansal2026application} reproduced) to $\e{1.6}{14}$ and the Delta MSE from $\e{2.4}{2}$ (PINN~\cite{bansal2026application}; $\e{1.1}{2}$ for PINN~\cite{bansal2026application} reproduced) to $\e{5.5}{17}$. In the development study of Appendix~\ref{sec:development} (Table~\ref{TableA1}), the Gamma MSE on this example is 2.1 for the DeepONet trained on FDM data and 1.8 for the soft-loss PI-DeepONets. These Greeks are obtained from the derivatives already used in the residual, so they can be evaluated on any grid without additional training or finite differencing.

\begin{table}[pos=htbp]
\centering\small\setlength{\tabcolsep}{3.5pt}
\caption{MSE of the Greeks on the $128\times128$ grid ($x\neq0$) comparing PINN~\cite{bansal2026application} reproduced and the Proposed Method (5 seeds). The last row reports the PINN~\cite{bansal2026application} values from Table~8 of \cite{bansal2026application} (200 epochs).}
\label{Table5}
\begin{tabular}{@{}l cc cc cc@{}}
\toprule
 & \multicolumn{2}{c}{Delta $\Delta$} & \multicolumn{2}{c}{Gamma $\Gamma$} & \multicolumn{2}{c}{Theta $\Theta$} \\
\cmidrule(lr){2-3}\cmidrule(lr){4-5}\cmidrule(l){6-7}
Problem & \shortstack{PINN~\cite{bansal2026application}\\reproduced} & \shortstack{Proposed\\Method} & \shortstack{PINN~\cite{bansal2026application}\\reproduced} & \shortstack{Proposed\\Method} & \shortstack{PINN~\cite{bansal2026application}\\reproduced} & \shortstack{Proposed\\Method} \\
\midrule
Example~1 Merton call & \e{1.1}{2} & \textbf{\e{1.6}{15}} & 2.2 & \textbf{\e{2.4}{13}} & \e{1.6}{4} & \textbf{\e{3.9}{16}} \\
Example~2 Merton put & \e{1.1}{2} & \textbf{\e{4.5}{17}} & 2.3 & \textbf{\e{1.2}{14}} & \e{1.8}{4} & \textbf{\e{1.6}{17}} \\
Example~3 smooth & \e{2.5}{8} & \textbf{\e{5.2}{13}} & \e{3.8}{6} & \textbf{\e{1.5}{10}} & \e{2.6}{9} & \textbf{\e{1.9}{13}} \\
Example~4 Kou call & \e{1.2}{2} & \textbf{\e{1.7}{15}} & 1.6 & \textbf{\e{2.4}{13}} & \e{1.7}{4} & \textbf{\e{3.8}{16}} \\
Example~5 Kou put & \e{1.1}{2} & \textbf{\e{5.5}{17}} & 1.8 & \textbf{\e{1.6}{14}} & \e{1.9}{4} & \textbf{\e{2.1}{17}} \\
Example~6, $\sigma(x,t)$ & \e{4.4}{3} & \textbf{\e{5.2}{16}} & 6.3 & \textbf{\e{6.5}{14}} & \e{6.7}{5} & \textbf{\e{2.9}{16}} \\
Example~7, $\sigma(V)$ & \e{1.7}{3} & \textbf{\e{2.9}{16}} & 16 & \textbf{\e{2.8}{14}} & \e{4.8}{6} & \textbf{\e{2.2}{16}} \\
\midrule
Example~5, PINN~\cite{bansal2026application} (Table~8) & \multicolumn{2}{c}{\e{2.4}{2}} & \multicolumn{2}{c}{\e{8.1}{1}} & \multicolumn{2}{c}{\e{1.5}{4}} \\
\bottomrule
\end{tabular}
\end{table}

\subsection{Generalised and nonlinear PIDEs}
\label{sec:gen}
The last two examples of \cite{bansal2026application} make the volatility depend on the state and on the price itself, which removes the constant coefficients assumed up to now.

\subsubsection{Example 6: local volatility $\sigma(x,t)$}
\begin{figure}[pos=htbp]
\centering
\includegraphics[width=\textwidth]{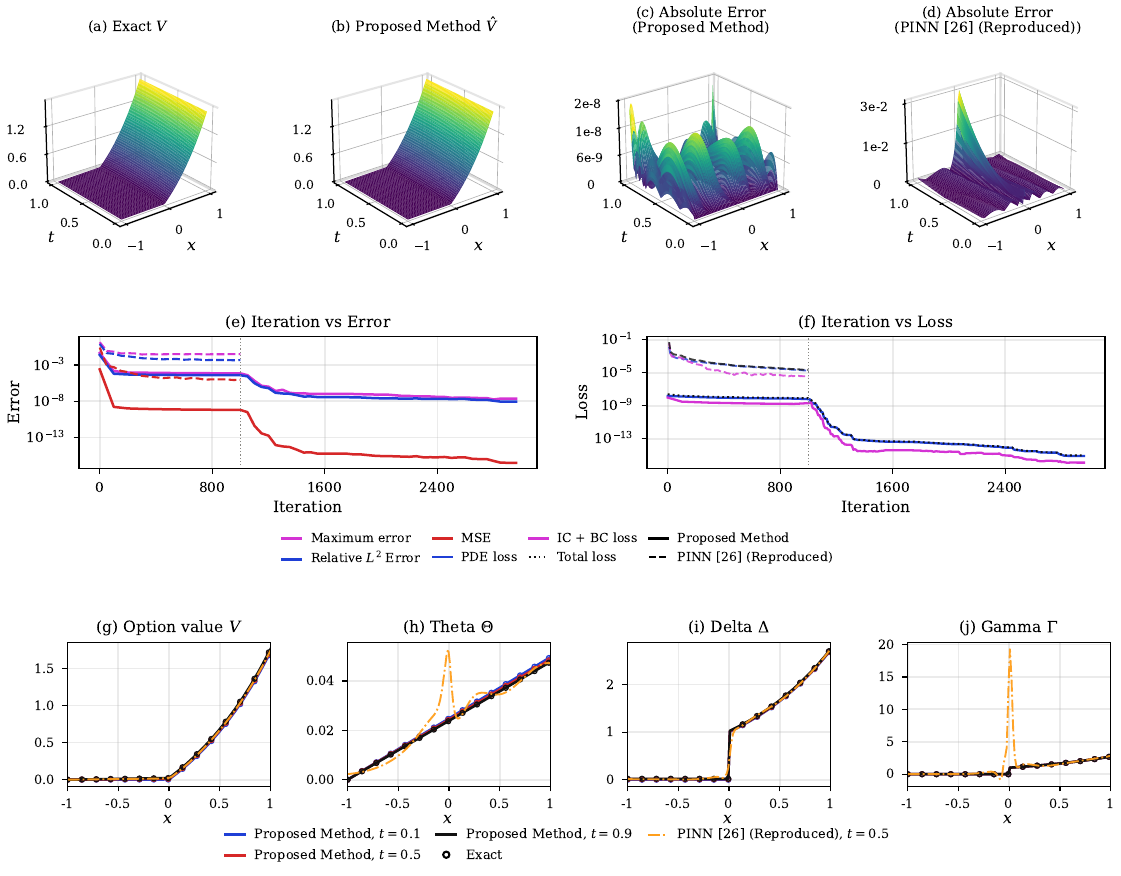}
\caption{Example~6, $\sigma(x,t)$: prices, errors, and Greeks vs.\ PINN~\cite{bansal2026application} reproduced.}
\label{Figure11}
\end{figure}

With the volatility $\sigma(x,t)=0.15(x+t)$ of \cite{bansal2026application}, the diffusion coefficient vanishes along the line $x=-t$, so the equation degenerates inside the domain. The Proposed Method is applied with no modification. It attains a maximum error of $\e{9.5}{9}\pm\e{3.8}{9}$ (MSE $\e{7.8}{18}$, 64\,s on a T4 GPU), while PINN~\cite{bansal2026application} is reported with $\e{2.7}{2}$ (1613\,s on a CPU) and PINN~\cite{bansal2026application} reproduced gives $\e{3.4}{2}$ (Figure~\ref{Figure11}). The PINN~\cite{bansal2026application} reproduced error again peaks at the strike ($\e{3.4}{2}$ for $|x|\le0.1$, $\e{1.0}{2}$ elsewhere), whereas the Proposed Method has $\e{3.5}{9}$ and $\e{6.1}{9}$. The corrected FDM~\cite{bansal2026application} reproduced is less accurate here than on the constant-volatility problems ($\e{7.9}{3}$), most likely because the degenerate diffusion is poorly resolved on the $128\times128$ grid. A mesh-free method does not face this difficulty.

\subsubsection{Example 7: nonlinear volatility $\sigma(V)$}
\begin{figure}[pos=htbp]
\centering
\includegraphics[width=\textwidth]{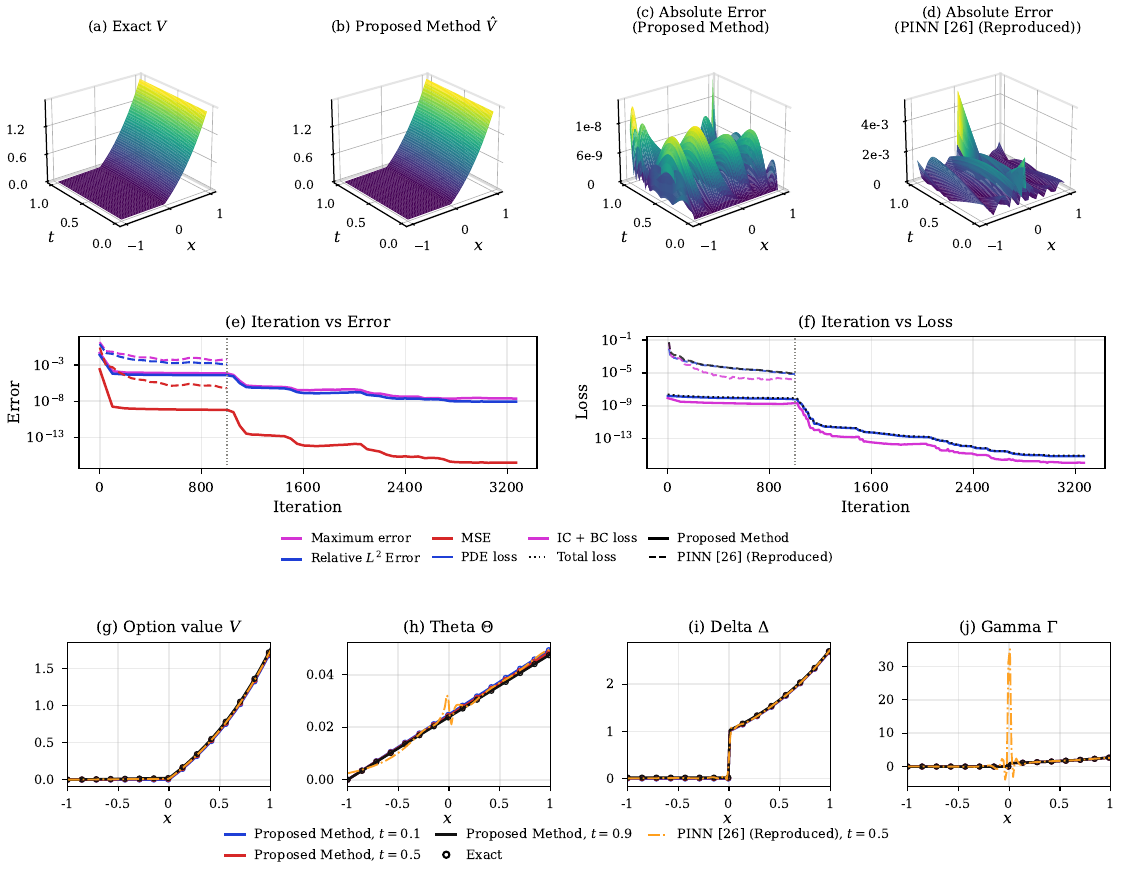}
\caption{Example~7, $\sigma(V)$: prices, errors, and Greeks vs.\ PINN~\cite{bansal2026application} reproduced.}
\label{Figure12}
\end{figure}

For the nonlinear model $\sigma(V)=0.15V$ of \cite{bansal2026application}, the residual \eqref{eq:res} contains $\sigma(\Vh)^2\Vh_{xx}$ and is evaluated exactly as written. No linearisation or fixed-point iteration is required, since the loss is minimised directly. The maximum error is $\e{9.4}{9}\pm\e{3.6}{9}$ (MSE $\e{7.8}{18}$, 62\,s on a T4 GPU), compared with $\e{3.8}{3}$ for PINN~\cite{bansal2026application} (2509\,s on a CPU) and $\e{6.3}{3}$ for PINN~\cite{bansal2026application} reproduced (Figure~\ref{Figure12}). This is the only kinked problem on which PINN~\cite{bansal2026application} gets below $10^{-2}$. A probable reason is that the diffusion $\tfrac12\sigma(V)^2$ vanishes where $V=0$, that is, on the out-of-the-money side of the kink, so diffusion does not smear the kink. Even so, the PINN~\cite{bansal2026application} error remains five to six orders of magnitude above that of the Proposed Method.

\subsection{Ablation and computational cost}
\label{sec:ablation}
The examples above show what the Proposed Method achieves; this subsection examines which of its components are responsible. Table~\ref{Table6} changes one component at a time on Example~5. Two components determine the accuracy: the form of the solution and the optimiser. When trained with the soft loss of \cite{bansal2026application}, our network stops at a relative $L_2$ error of $\e{2.9}{2}$, the same level as PINN~\cite{bansal2026application}; neither residual-adaptive sampling nor additional weight near $x=0$ changes this, which is consistent with the sensitivity studies of \cite{bansal2026application}. Moving the payoff into the lift reduces the error to $\e{3.2}{8}$, a factor of about $10^{6}$, and building in the boundary conditions reduces it further to $\e{2.1}{9}$. Once the lift is present, a plain $6\times20$ tanh PINN also reaches $\e{3.6}{8}$; the operator network and the GELU activation account for the last order of magnitude. On the optimiser side, refining with SciPy's L-BFGS-B on the CPU stops at $\e{6.2}{5}$, whereas the compiled L-BFGS on the GPU reaches $\e{2.1}{9}$. The remaining choices matter little: the sampling rule, the number of quadrature intervals, the number of time levels and the precision of the Adam stage alter the error by less than a factor of two. Time slicing reduces the training time from 593\,s (one quadrature per point) to 104\,s at the same accuracy. When $F$ is built independently with 4000 quadrature nodes, the error increases to $\e{1.3}{5}$, which is the error of the 200-interval rule itself. The accuracy reported above therefore applies to the discrete problem with consistent forcing, as in \cite{bansal2026application}; against the continuous problem it is limited by the quadrature and not by the network.

\begin{table}[pos=htbp]
\centering\small\setlength{\tabcolsep}{4pt}
\caption{Ablation on Example~5: relative $L_2$ error and time when one component is changed ($^{\star}$: Proposed Method; $^{\dagger}$: setting of \cite{bansal2026application}). Run under a two-jobs-per-GPU batch schedule; dedicated single-GPU times are reported in Table~\ref{TableCost}.}
\label{Table6}
\begin{tabular}[t]{@{}lcr@{}}
\toprule
Variant & Relative $L_2$ error & Time (s) \\
\midrule
\multicolumn{3}{@{}l}{\textit{Solution form}} \\
\quad soft loss$^{\dagger}$ & \e{2.9}{2} & 131 \\
\quad soft loss + adaptive sampling & \e{2.9}{2} & 131 \\
\quad soft loss + weighting near $x=0$ & \e{2.9}{2} & 76 \\
\quad payoff lift, soft BCs & \e{3.2}{8} & 114 \\
\quad payoff lift, exact BCs$^{\star}$ & \e{2.1}{9} & 104 \\
\multicolumn{3}{@{}l}{\textit{Optimiser}} \\
\quad Adam only & \e{8.2}{6} & 11 \\
\quad Adam + SciPy L-BFGS-B & \e{6.2}{5} & 14 \\
\quad Adam + GPU L-BFGS$^{\star}$ & \e{2.1}{9} & 104 \\
\multicolumn{3}{@{}l}{\textit{Network}} \\
\quad PINN $6\times20$, tanh, lift$^{\dagger}$ & \e{3.6}{8} & 112 \\
\quad PI-DeepONet, tanh & \e{1.9}{8} & 108 \\
\quad PI-DeepONet, GELU$^{\star}$ & \e{2.1}{9} & 104 \\
\bottomrule
\end{tabular}
\hspace{2em}
\begin{tabular}[t]{@{}lcr@{}}
\toprule
Variant & Relative $L_2$ error & Time (s) \\
\midrule
\multicolumn{3}{@{}l}{\textit{Sampling}} \\
\quad LHS$^{\star\dagger}$ & \e{2.1}{9} & 104 \\
\quad Sobol \cite{sobol1967distribution} & \e{2.2}{9} & 110 \\
\quad residual-adaptive (RAD) & \e{1.8}{9} & 110 \\
\quad half of the points near $x=0$ & \e{3.8}{9} & 99 \\
\multicolumn{3}{@{}l}{\textit{Quadrature and time levels}} \\
\quad $n_q=50$ & \e{1.5}{9} & 98 \\
\quad $n_q=400$ & \e{2.1}{9} & 139 \\
\quad one quadrature per point & \e{2.3}{9} & 593 \\
\quad $n_s=32$ levels$^{\star}$ & \e{2.1}{9} & 104 \\
\quad $F$ built with 4000 nodes & \e{1.3}{5} & 68 \\
\multicolumn{3}{@{}l}{\textit{Precision}} \\
\quad float64 throughout & \e{1.6}{9} & 120 \\
\quad float32 Adam, float64 L-BFGS$^{\star}$ & \e{2.1}{9} & 104 \\
\bottomrule
\end{tabular}
\end{table}

\paragraph{Cost}
Across the six non-smooth benchmarks, the Proposed Method has 29\,313 parameters compared with 2\,181 for PINN~\cite{bansal2026application} reproduced, yet it uses less than half the GPU working memory per training step (56.2--63.5\,MB against 157.9--159.0\,MB) and trains 1.4--2.1 times faster on the same Tesla T4 GPU (Table~\ref{TableCost}). The reason is the time-sliced quadrature: the network is evaluated at $32\times201$ quadrature nodes rather than $700\times201$. On Example~5 specifically, training takes 60\,s for the Proposed Method against 115\,s for PINN~\cite{bansal2026application} reproduced (a speed-up of $1.92\times$), requiring 63.5\,MB versus 157.9\,MB of GPU memory, and the full $128\times128$ grid is evaluated in 3.9\,ms. For information, the corrected FDM~\cite{bansal2026application} reproduced runs on a CPU in 0.9\,s on $128\times128$ and 15\,s on $512\times512$ with errors of $1.9\times10^{-3}$ and $4.9\times10^{-4}$, compared with $2.9\times10^{-9}$ for the Proposed Method.

\subsection{Genuine prices and changing parameters}
\label{sec:param}
All the examples so far use the manufactured sources of \cite{bansal2026application}. We now move to genuine prices ($F=0$), for which no closed form exists, and to the case in which the model parameters change. For $F=0$ the reference is a Crank--Nicolson \cite{crank1947practical} solution on an $800\times1000$ grid. With the Black--Scholes lift, the Proposed Method attains maximum errors of $\e{4.4}{4}$, $\e{1.1}{3}$, $\e{1.1}{3}$ and $\e{3.9}{4}$ for the Merton call, Merton put, Kou call and Kou put, compared with $\e{1.4}{2}$, $\e{8.8}{3}$, $\e{1.4}{2}$ and $\e{8.7}{3}$ for PINN~\cite{bansal2026application} reproduced, i.e.\ 8--31 times more accurate. The development study gives the same ranking ($3.3$--$\e{3.9}{4}$ for the Proposed Method, against $6.2\times10^{-3}$--$\e{9.7}{3}$ for the soft-loss PI-DeepONets and $4.2$--$\e{5.1}{3}$ for the DeepONet trained on FDM data). The errors are larger than for the manufactured problems because the lift now contains only the Black--Scholes part of the price, so the whole jump correction must be learned from the residual.

\begin{figure}[pos=htbp]
\centering
\includegraphics[width=\textwidth]{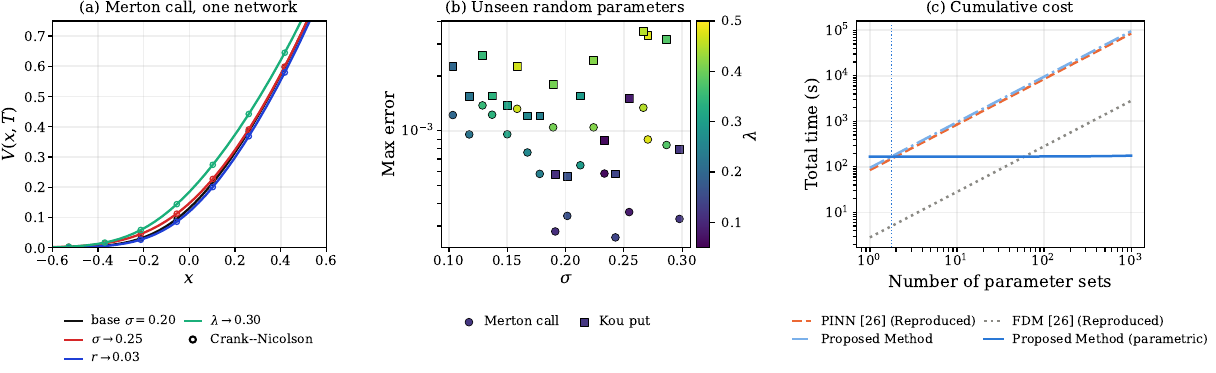}
\caption{Parametric Proposed Method vs.\ PINN~\cite{bansal2026application} reproduced and FDM~\cite{bansal2026application} reproduced.}
\label{Figure13}
\end{figure}

Whenever the volatility, rate or jump intensity changes, PINN~\cite{bansal2026application} reproduced has to be trained again. Table~\ref{Table7} compares this with the parametric PI-DeepONet of Section~\ref{sec:param-op}, trained once on $(\sigma,r,\lambda)\in[0.1,0.3]\times[0.01,0.08]\times[0.05,0.5]$. The trained network prices each scenario on the full $128\times128$ grid in 8\,ms with a maximum error of $\e{2.5}{4}$--$\e{1.7}{3}$. This is 4--60 times below a re-trained PINN~\cite{bansal2026application} reproduced and of the same order as FDM~\cite{bansal2026application} reproduced. On 20 random parameter sets not used in training (Figure~\ref{Figure13}b), the mean maximum error is $\e{8.5}{4}$ for the Merton call and $\e{2.1}{3}$ for the Kou put. The single training run (296\,s for Merton, 280\,s for Kou on a T4 GPU) costs about as much as one PINN~\cite{bansal2026application} reproduced GPU run, so it pays for itself from the second parameter set onward; for information, FDM~\cite{bansal2026application} reproduced runs on a CPU (2.5--4.3\,s per set), and the cumulative cost comparison is shown in Figure~\ref{Figure13}c.

\begin{table}[pos=htbp]
\centering\footnotesize\setlength{\tabcolsep}{3pt}
\caption{New parameter sets ($F=0$): maximum error against Crank--Nicolson and time per parameter set. PINN~\cite{bansal2026application} reproduced (T4 GPU), Proposed Method (single-instance, T4 GPU), and FDM~\cite{bansal2026application} reproduced (CPU) are run per parameter set; Proposed Method (parametric, T4 GPU) is trained once (296\,s Merton, 280\,s Kou). CPU and GPU runtimes are listed for information only.}
\label{Table7}
\resizebox{\textwidth}{!}{%
\begin{tabular}{@{}l cccc rrrr@{}}
\toprule
 & \multicolumn{4}{c}{Max error} & \multicolumn{4}{c}{Time per parameter set (s)} \\
\cmidrule(lr){2-5}\cmidrule(l){6-9}
Scenario & \shortstack{PINN~\cite{bansal2026application}\\reproduced} & \shortstack{Proposed\\Method} & \shortstack{FDM~\cite{bansal2026application}\\reproduced} & \shortstack{Proposed Method\\(parametric)} & \shortstack{PINN~\cite{bansal2026application}\\reproduced} & \shortstack{Proposed\\Method} & \shortstack{FDM~\cite{bansal2026application}\\reproduced} & \shortstack{Proposed Method\\(parametric)} \\
\midrule
\multicolumn{9}{@{}l}{\itshape Merton call} \\
base, $\sigma=0.20$ & \e{1.3}{2} & \e{4.1}{4} & \e{3.6}{4} & \textbf{\e{2.7}{4}} & 263 & 186 & 2.7 & \textbf{0.008} \\
$\sigma\to0.25$ & \e{1.4}{2} & \e{3.2}{4} & \textbf{\e{2.9}{4}} & \e{2.9}{4} & 234 & 172 & 4.2 & \textbf{0.008} \\
$r\to0.03$ & \e{1.5}{2} & \e{4.4}{4} & \e{3.6}{4} & \textbf{\e{2.5}{4}} & 235 & 174 & 2.5 & \textbf{0.008} \\
$\lambda\to0.30$ & \e{1.1}{2} & \e{1.4}{3} & \textbf{\e{3.6}{4}} & \e{5.9}{4} & 260 & 170 & 2.6 & \textbf{0.008} \\
\multicolumn{9}{@{}l}{\itshape Kou put} \\
base, $\sigma=0.20$ & \e{6.9}{3} & \textbf{\e{1.6}{4}} & \e{3.6}{4} & \e{7.7}{4} & 252 & 181 & 2.6 & \textbf{0.008} \\
$\sigma\to0.25$ & \e{9.2}{3} & \textbf{\e{2.6}{4}} & \e{2.9}{4} & \e{1.1}{3} & 249 & 171 & 4.3 & \textbf{0.008} \\
$r\to0.03$ & \e{7.6}{3} & \textbf{\e{2.2}{4}} & \e{3.6}{4} & \e{1.1}{3} & 220 & 177 & 2.5 & \textbf{0.008} \\
$\lambda\to0.30$ & \e{7.7}{3} & \e{1.4}{3} & \textbf{\e{7.5}{4}} & \e{1.7}{3} & 232 & 171 & 2.5 & \textbf{0.008} \\
\bottomrule
\end{tabular}}
\end{table}

\subsection{Real market data}
\label{sec:market}
\begin{figure}[pos=htbp]
\centering
\includegraphics[width=\textwidth]{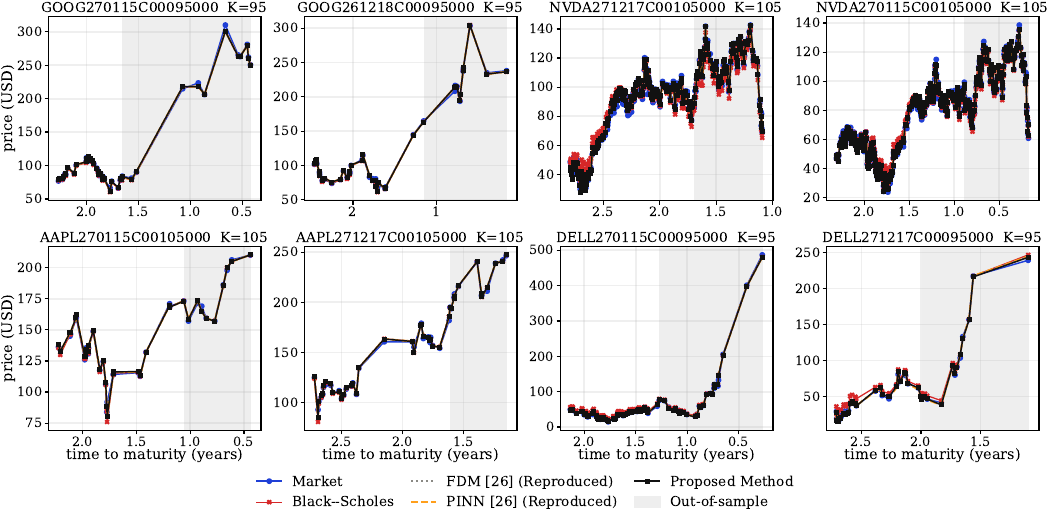}
\caption{Real call prices: market, Black--Scholes, and calibrated Merton PIDE solvers.}
\label{Figure14}
\end{figure}

Table~9 of \cite{bansal2026application} compares PINN~\cite{bansal2026application} prices with Yahoo Finance quotes for call options on Alphabet (GOOG), NVIDIA (NVDA), Apple (AAPL) and Dell (DELL), but neither the price history nor the calibrated parameters are made public. We therefore repeated the test with a reproducible protocol: daily closes of the same contracts and of their underlying stocks were downloaded, the Merton model was calibrated on the first 70\,\% of the trading days, and every method was evaluated on the remaining 30\,\%. Four of the eight contracts are no longer provided by Yahoo Finance (three have expired and AAPL270617C00105000 is not listed), so each was replaced by the listed contract with the same strike and the nearest expiry. Table~\ref{Table8} gives the out-of-sample MSE. The calibrated PIDE fits the market better than Black--Scholes with historical volatility (mean MSE 5.8 against 9.6\,USD$^2$), and the three PIDE solvers give almost the same MSE, since the fit is determined by the model and not by the solver. Measured as numerical error against a fine Crank--Nicolson solution of the same calibrated PIDE, FDM~\cite{bansal2026application} reproduced is the most accurate on these long-dated contracts (0.03\,USD on average), followed by PINN~\cite{bansal2026application} reproduced (0.30\,USD) and the Proposed Method (0.81\,USD); the latter two stay well below the market error. Figure~\ref{Figure14} displays the eight price paths. On all days the three PIDE solvers lie on top of one another, whereas Black--Scholes with historical volatility departs visibly from the market on the NVDA contracts. The remaining gap to the market on the out-of-sample days (shaded) is model error and is common to the three solvers.

\begin{table}[pos=htbp]
\centering\small\setlength{\tabcolsep}{3.0pt}
\caption{Real call prices: out-of-sample MSE (USD$^2$); Merton PIDE calibrated on the first 70\,\% of days. BS: Black--Scholes; columns 2--3 are reported values from Table~9 of \cite{bansal2026application}; columns 5--7 compare FDM~\cite{bansal2026application} reproduced, PINN~\cite{bansal2026application} reproduced, and the Proposed Method on the calibrated Merton PIDE. $^{\dagger}$Replaced contract (nearest expiry, same strike).}
\label{Table8}
\begin{tabular}{@{}l cc c ccc@{}}
\toprule
 & \multicolumn{2}{c}{Reported in \cite{bansal2026application}} & & \multicolumn{3}{c}{Calibrated Merton PIDE} \\
\cmidrule(lr){2-3}\cmidrule(l){5-7}
Contract & PINN~\cite{bansal2026application} & BS & BS (this data) & \shortstack{FDM~\cite{bansal2026application}\\reproduced} & \shortstack{PINN~\cite{bansal2026application}\\reproduced} & \shortstack{Proposed\\Method} \\
\midrule
GOOG251219C00095000$^{\dagger}$ & 14.55 & 40.07 & 12.98 & 12.59 & 12.35 & \textbf{12.10} \\
GOOG261218C00095000 & 16.82 & 20.38 & 4.43 & 4.43 & 4.43 & 4.43 \\
NVDA271217C00105000 & 28.00 & 234.82 & 17.44 & 4.22 & \textbf{4.14} & 5.43 \\
NVDA260918C00105000$^{\dagger}$ & 16.30 & 154.25 & 5.17 & 2.61 & 2.61 & 2.63 \\
AAPL270617C00105000$^{\dagger}$ & 6.89 & 25.54 & 3.16 & 3.16 & 3.16 & 3.18 \\
AAPL271217C00105000 & 6.59 & 27.09 & 2.57 & 2.56 & \textbf{2.55} & 2.58 \\
DELL270115C00095000 & 8.87 & 89.53 & 13.84 & 11.96 & \textbf{11.44} & 12.17 \\
DELL260618C00095000$^{\dagger}$ & 9.45 & 63.84 & 17.52 & \textbf{4.54} & 5.68 & 4.81 \\
\midrule
Mean & 13.43 & 81.94 & 9.64 & 5.76 & 5.80 & 5.92 \\
\bottomrule
\end{tabular}
\end{table}

\subsection{Results for the American put under the Heston model}
\label{sec:heston}
To move beyond the European problems of \cite{bansal2026application}, we apply the same design to the free-boundary problem \eqref{eq:lcp} with the parameters of \cite{rohan2026american} (Table~\ref{Table2}), together with the changes listed in Section~\ref{sec:american}. The reference is our own implementation of the operator-splitting Crank--Nicolson scheme of Ikonen and Toivanen \cite{ikonen2009operator} on a stretched $512\times256\times400$ grid. Its prices match those of Zvan et al.\ \cite{zvan1998penalty} and Thakoor et al.\ \cite{thakoor2018rbf} to within $2\times10^{-4}$.

Table~\ref{Table9} compares the prices at the ten benchmark points. Checking the reference values of \cite{rohan2026american} against the converged solution exposes three problems. (i) The row attributed to Ikonen and Toivanen is mis-printed (for example 1.1046 and 0.5129 in place of 1.1076 and 0.5200) and departs from the converged price by up to $\e{1.0}{2}$. (ii) The error row of \cite{rohan2026american} was computed against this row; relative to the converged price the error of the coupled PINN is up to $\e{7.2}{3}$, with a mean of $\e{3.0}{3}$. (iii) The Clarke--Parrott \cite{clarke1999multigrid} value 1.1329 at $v=0.25$, $S=9$ is inconsistent with every other reference, which give about 1.333. The Proposed Method reproduces the ten prices with a maximum error of $\e{1.0}{3}\pm\e{0.4}{3}$ over three seeds (mean error $\e{3.8}{4}$), seven times below the coupled PINN. It achieves this with one network, one loss and no curriculum, whereas \cite{rohan2026american} requires a second network for the exercise boundary and a three-phase training schedule.

\begin{table}[pos=htbp]
\centering\small\setlength{\tabcolsep}{4pt}
\caption{American Heston put at $t=0$ ($T=0.25$). Reference: converged Ikonen--Toivanen FDM; other rows from \cite{rohan2026american}; Proposed Method: 3 seeds.}
\label{Table9}
\begin{tabular}{@{}cl ccccc@{}}
\toprule
$v$ & Method & $S=8$ & $S=9$ & $S=10$ & $S=11$ & $S=12$ \\
\midrule
\multirow{6}{*}{0.0625} & Reference (FDM) & 2.0000 & 1.1076 & 0.5200 & 0.2137 & 0.0820 \\
 & Ikonen--Toivanen, as printed in \cite{rohan2026american} & 2.0001 & 1.1046 & 0.5129 & 0.2099 & 0.0820 \\
 & Coupled PINN \cite{rohan2026american} & 2.0000 & 1.1102 & 0.5187 & 0.2065 & 0.0778 \\
 & Proposed Method & 2.0000 & 1.1067 & 0.5198 & 0.2139 & 0.0826 \\
 & Absolute error (coupled PINN) & 0 & \e{2.6}{3} & \e{1.3}{3} & \e{7.2}{3} & \e{4.2}{3} \\
 & Absolute error (Proposed Method) & \textbf{0} & \textbf{\e{8.9}{4}} & \textbf{\e{2.0}{4}} & \textbf{\e{2.9}{4}} & \textbf{\e{5.5}{4}} \\
\midrule
\multirow{6}{*}{0.25} & Reference (FDM) & 2.0784 & 1.3336 & 0.7960 & 0.4482 & 0.2428 \\
 & Ikonen--Toivanen, as printed in \cite{rohan2026american} & 2.0747 & 1.3257 & 0.7858 & 0.4401 & 0.2385 \\
 & Coupled PINN \cite{rohan2026american} & 2.0812 & 1.3393 & 0.7991 & 0.4473 & 0.2403 \\
 & Proposed Method & 2.0783 & 1.3340 & 0.7962 & 0.4486 & 0.2433 \\
 & Absolute error (coupled PINN) & \e{2.8}{3} & \e{5.7}{3} & \e{3.1}{3} & \e{9.5}{4} & \e{2.5}{3} \\
 & Absolute error (Proposed Method) & \textbf{\e{2.6}{4}} & \textbf{\e{4.2}{4}} & \textbf{\e{3.5}{4}} & \textbf{\e{3.6}{4}} & \textbf{\e{4.8}{4}} \\
\bottomrule
\end{tabular}
\par\smallskip\parbox{\linewidth}{\footnotesize Proposed-model errors are means over the seeds of the absolute errors.}
\end{table}

Table~\ref{Table10} lists Delta and Vega, where Vega is $2\sqrt v\,\partial V/\partial v$; this is the quantity tabulated in \cite{rohan2026american}, whose formula is written as $2\sigma\,\partial V/\partial v$ using the symbol for the volatility of volatility. Two of the reference values given there cannot be correct. At $S=8$ the option lies in the exercise region, where $V=K-S$, so $\Delta=-1$ and Vega $=0$ exactly; the MATLAB Delta is $-0.9474$ and Rouah's Vega is $-0.005$. The Greeks of the Proposed Method are automatic derivatives of the trained price. Their maximum errors are $\e{2.8}{3}$ for Delta and $\e{5.8}{3}$ for Vega, compared with $\e{1.1}{2}$ and $\e{2.2}{2}$ for the coupled PINN.

\begin{table}[pos=htbp]
\centering\small\setlength{\tabcolsep}{4pt}
\caption{American Heston put at $v=0.0625$: Delta and Vega ($2\sqrt v\,\partial_vV$), other values from \cite{rohan2026american} (top), and solver cost (bottom; work: collocation-gradient evaluations; n/r: not reported).}
\label{Table10}
\begin{tabular}{@{}ll ccccc@{}}
\toprule
 & Method & $S=8$ & $S=9$ & $S=10$ & $S=11$ & $S=12$ \\
\midrule
\multirow{5}{*}{$\Delta$} & Reference (FDM) & $-1.0000$ & $-0.7474$ & $-0.4328$ & $-0.1997$ & $-0.0796$ \\
 & MATLAB FDM \cite{rohan2026american} & $-0.9474$ & $-0.7421$ & $-0.4476$ & $-0.2169$ & $-0.0892$ \\
 & Rouah \cite{rohan2026american} & $-0.999$ & $-0.731$ & $-0.431$ & $-0.211$ & $-0.086$ \\
 & Coupled PINN \cite{rohan2026american} & $-1.0000$ & $-0.7363$ & $-0.4373$ & $-0.2028$ & $-0.0758$ \\
 & Proposed Method & $-1.0000$ & $-0.7446$ & $-0.4326$ & $-0.1992$ & $-0.0795$ \\
\midrule
\multirow{5}{*}{Vega} & Reference (FDM) & 0.0000 & 0.6946 & 0.8933 & 0.6835 & 0.3921 \\
 & MATLAB FDM \cite{rohan2026american} & 0.0000 & 0.6907 & 0.8950 & 0.6909 & 0.3912 \\
 & Rouah \cite{rohan2026american} & $-0.005$ & 0.848 & 0.983 & 0.675 & 0.317 \\
 & Coupled PINN \cite{rohan2026american} & 0.0000 & 0.7170 & 0.8904 & 0.6902 & 0.3861 \\
 & Proposed Method & 0.0000 & 0.7004 & 0.8950 & 0.6828 & 0.3902 \\
\bottomrule
\end{tabular}

\medskip
\begin{tabular}{@{}lrrrcc@{}}
\toprule
Solver & Parameters & Training work & Time (s) & Memory (MB) & Max error \\
\midrule
FDM $128\times64\times100$ (CPU) & -- & -- & 0.8 & -- & \e{3.7}{4} \\
FDM $384\times192\times300$ (CPU) & -- & -- & 24.3 & -- & \e{2.1}{5} \\
Coupled PINN \cite{rohan2026american} (2 networks) & 32\,514 & $1.1\times10^{9}$ & n/r & n/r & \e{7.2}{3} \\
Proposed Method (one network, T4 GPU) & 29\,377 & $2.6\times10^{8}$ & 1332 & 1513 & \textbf{\e{1.0}{3}} \\
\bottomrule
\end{tabular}
\end{table}

\begin{figure}[pos=htbp]
\centering
\includegraphics[width=\textwidth]{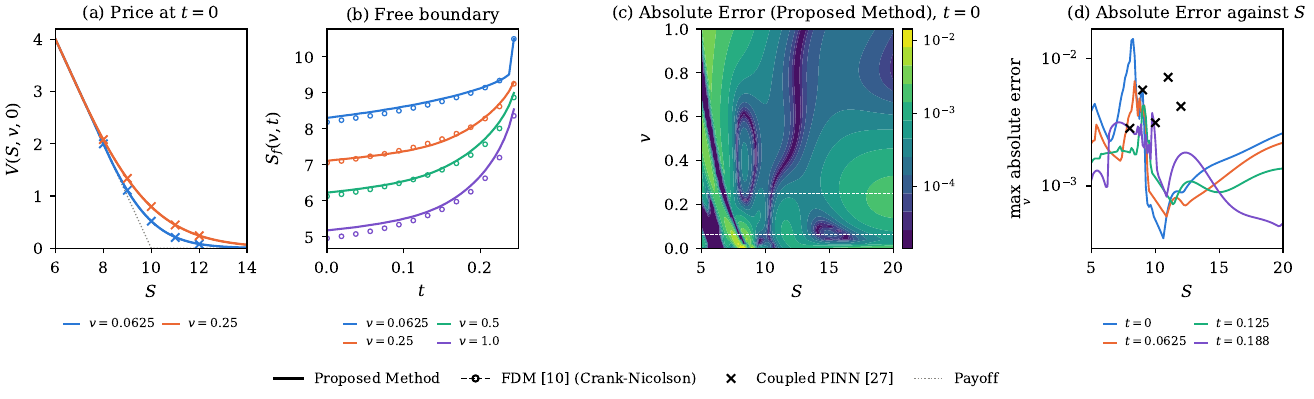}
\caption{American Heston put: prices, free boundary, and errors vs.\ Coupled PINN~\cite{rohan2026american}.}
\label{Figure15}
\end{figure}

Figure~\ref{Figure15} shows the price, the exercise boundary and the error. For all four variance levels the exercise boundary of the Proposed Method follows the FDM boundary, with a largest deviation of 0.25 in $S$ (mean over seeds), mostly at early times. Over the whole region $S\in[5,20]$, $v\in[0,1]$ and four time levels, the maximum error is $\e{1.2}{2}$ and the mean absolute error is $\e{6.8}{4}$. The largest errors lie along the exercise boundary at small variance (Figure~\ref{Figure15}c), where the second derivative of the price jumps by $2rK/v$; this is the American counterpart of the strike kink, and the lift does not cover it. Two ablations support the design. With a Black--Scholes lift in place of the European Heston price, the benchmark error more than doubles ($\e{2.3}{3}$); with plain LHS points in place of points concentrated near the exercise region, the global error grows to $\e{3.2}{2}$. The Proposed Method needs 4.3 times fewer collocation-point gradient evaluations than the coupled PINN and evaluates the full $121\times51$ price surface in 22\,ms. For this two-dimensional problem a fine FDM is still the cheapest way to obtain one price surface (Table~\ref{Table10}); the advantage of the Proposed Method lies in comparison with the neural alternative.

\vspace{-1.8\baselineskip}
\section{Discussion}
\label{sec:discussion}
The numerical results lead to three questions, which are addressed in order: why PINN~\cite{bansal2026application} levels off near $5\times10^{-2}$ on the kinked problems while the Proposed Method does not, in which situations the Proposed Method is preferable to a grid solver, and which cases it cannot yet handle.

\subsection{Why the PINN stalls and the Proposed Method does not}
Three observations indicate a common cause. The first is that on every kinked problem the PINN~\cite{bansal2026application} reproduced error is largest at the strike, roughly twice its value elsewhere (panel d of Figs.~\ref{Figure5}--\ref{Figure10}), whereas on the smooth Example~3 PINN~\cite{bansal2026application} reaches $10^{-5}$--$10^{-4}$ with no trouble (Table~\ref{Table4}). The second is that FDM~\cite{bansal2026application} reproduced, which involves no neural network, levels off at the same $3$--$6\times10^{-2}$ on Examples~1, 2, 4, 5 and 6 once it receives the same forcing (Remark~\ref{rem:fdm}, Figure~\ref{Figure8}). The third is that our own network, when trained with the soft loss of \cite{bansal2026application}, stops at $\e{2.9}{2}$ (Table~\ref{Table6}), and so do the four soft-loss variants of Appendix~\ref{sec:development} (Table~\ref{TableA1}); none of the remedies explored in \cite{bansal2026application} (other quadrature rules, activations, optimisers, sampling strategies or loss weights) changes this. The barrier is therefore determined by the payoff: a smooth function cannot reproduce the corner of $\phi$, and in the manufactured problems that corner remains for all $t$. When the corner is absorbed into the lift, the network is left with a smooth target, and the error falls by a factor of about $10^{6}$ in a single step (Table~\ref{Table3}). The Greeks show the same behaviour (Table~\ref{Table5}, Figure~\ref{FigureA4}): PINN~\cite{bansal2026application} reproduced replaces the jump of $\Delta$ with a smooth ramp, and this produces the large Gamma error reported in \cite{bansal2026application}.

The optimiser is the second factor. Once the kink has been removed, Adam in single precision reaches roughly $10^{-5}$ and goes no further. The compiled L-BFGS in double precision brings the error down to $10^{-9}$--$10^{-8}$, which is four orders of magnitude below the SciPy implementation of the same algorithm applied to the same loss (Table~\ref{Table6}). Much of the improvement thus comes from running the second-order stage to convergence in double precision, which costs little on a GPU after the loss has been compiled.

The operator structure also brings two practical advantages. The branch network is evaluated only once per step, so the additional cost relative to a PINN is small, and the time-sliced quadrature more than offsets it: on identical GPU hardware, the Proposed Method trains 1.4--2.1 times faster than PINN~\cite{bansal2026application} reproduced across the six non-smooth benchmarks and needs less than half of the GPU memory (Table~\ref{TableCost}, Section~\ref{sec:ablation} and Appendix~\ref{app:arch}). In addition, since the branch network takes the input as an argument, a single trained model can be reused, as the parametric version demonstrates (Table~\ref{Table7}, Figure~\ref{Figure13}). The same construction extends to the American put, where one network is about seven times more accurate than the coupled PINN of \cite{rohan2026american} (Table~\ref{Table9}, Figure~\ref{Figure15}).

\subsection{When to use the Proposed Method}
When a single price surface is needed in one or two space dimensions, a carefully built finite-difference scheme is still the least expensive solver, and on the long-dated market contracts of Section~\ref{sec:market} it was also the most accurate (Table~\ref{Table8}, Figure~\ref{Figure14}). The Proposed Method becomes the better option in three cases: when many related problems must be solved, such as calibration, scenario analysis and risk runs, where the parametric network prices a new parameter set in 8\,ms; when accurate Greeks are required throughout the domain; and when a neural solver is desired in any case, since it is then several orders of magnitude more accurate than PINN~\cite{bansal2026application} reproduced at lower GPU cost.

\subsection{Limitations and a research plan}
\label{sec:limits}
We observed four limitations, each of which is described below together with its cause and the remedy we plan to pursue. First, the errors of $10^{-9}$ apply to the discrete problem, while against the continuous problem they are about $10^{-5}$. The cause is the 200-interval trapezoidal rule, used in the same way as in \cite{bansal2026application}, and the planned remedy is higher-order or adaptive quadrature of the jump integral. Second, a fine finite-difference grid is cheaper for one price surface in one or two dimensions and was more accurate on long-dated market contracts. The cause is that grid methods are efficient in low dimension, whereas the network has to be trained once for each contract. The planned remedy is to move to multi-asset (basket) options with jumps, where grids become impractical, and to train operators over contracts. Third, the parametric network is less accurate than a network trained for a single instance, with errors of $10^{-3}$ against $10^{-4}$. The cause is that one network has to cover a whole parameter box, and the planned remedy is larger branch input sets together with derivative-informed training \cite{noguer2026derivative}. Fourth, the American Heston error near the exercise boundary at small variance is about $10^{-2}$. The cause is a jump of $V_{xx}$ of size $2rK/v$ at the free boundary, which the lift does not cover, and the planned remedy is boundary-adapted sampling and a parametric American Heston operator.


\section{Conclusion}
\label{sec:conclusion}

This work shows that handling the payoff analytically and learning the solution with a physics-informed operator network can work well together on difficult option-pricing problems. The payoff-lifted PI-DeepONet writes the pricing solution as the sum of an analytical lift and a learned correction. The lift absorbs the irregularity of the payoff and meets the prescribed initial and boundary conditions. The nonlocal jump integral is evaluated efficiently with a time-sliced trapezoidal rule, and Adam and L-BFGS optimisation on the GPU allow training without any labelled solution data. On the six non-smooth benchmarks of \cite{bansal2026application}, the maximum pricing error drops from about $5\times10^{-2}$ to $10^{-9}$--$10^{-8}$, and on the smooth benchmark the error is 560 times lower than that of the best PINN~\cite{bansal2026application} considered. The concentration of error near the strike disappears, the Greeks are recovered with mean squared errors below $10^{-9}$, and training runs $1.4$--$2.1\times$ faster across the six non-smooth benchmarks while using less than half of the GPU memory relative to PINN~\cite{bansal2026application} reproduced on identical GPU hardware. The ablation study singles out the analytical treatment of the payoff and the double-precision L-BFGS stage as the main sources of these gains. The parameter-conditioned formulation goes beyond single pricing problems: after one training stage it prices unseen combinations of volatility, interest rate and jump intensity in 8\,ms. When extended to American puts under the Heston model, it reduces pricing errors roughly sevenfold at standard benchmark points, and several reference values were revisited and corrected along the way. Together, these results show the value of building known analytical structure into physics-informed deep operator networks, which gives an accurate, computationally efficient and reusable framework for option pricing across a range of financial models.

\appendix
\setcounter{figure}{0}\setcounter{table}{0}\setcounter{equation}{0}
\renewcommand{\thetable}{A.\arabic{table}}\renewcommand{\thefigure}{A.\arabic{figure}}
\refstepcounter{section}
\section*{Appendix A. Development of the Proposed Method: comparison of model variants}
\label{sec:development}
\begin{figure}[pos=htbp]
\centering
\includegraphics[width=0.9\textwidth]{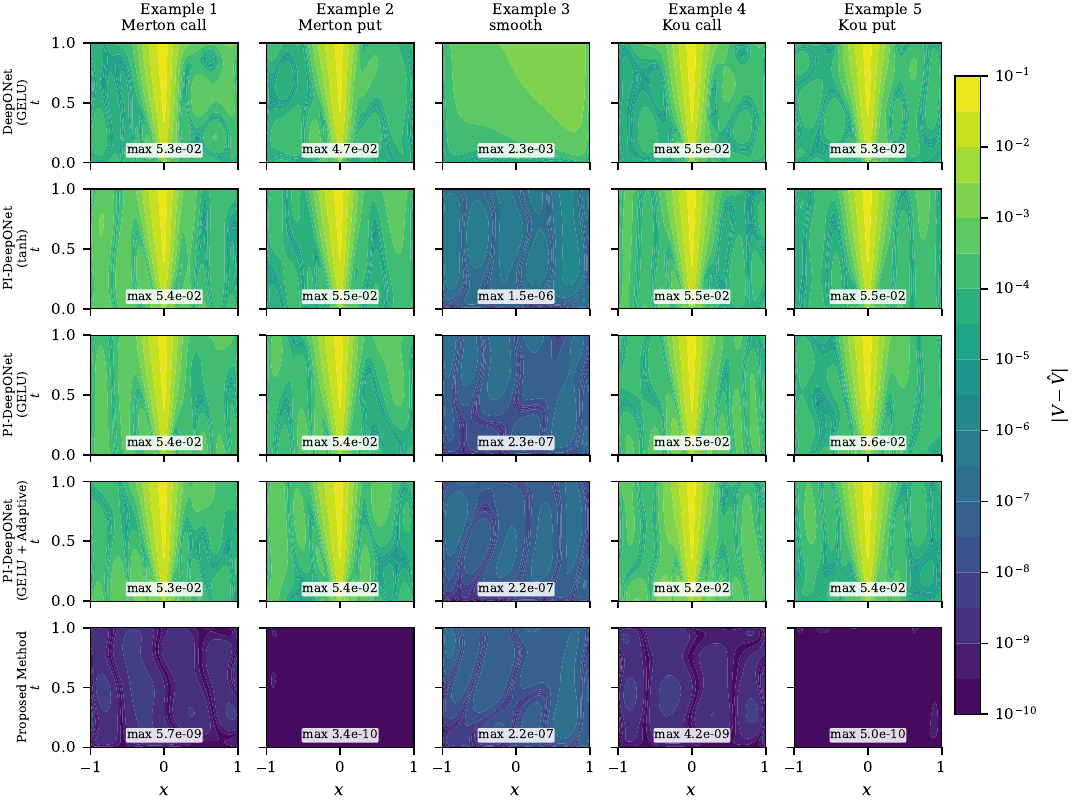}
\caption{Absolute error $|V-\Vh|$ of the five development models on Examples~1--5.}
\label{FigureA1}
\end{figure}

\begin{figure}[pos=htbp]
\centering
\includegraphics[width=\textwidth]{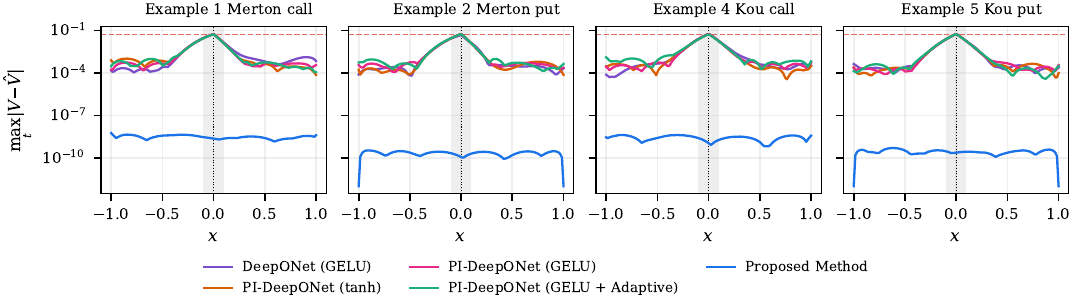}
\caption{Maximum error over $t$ against $x$ for the five models (shaded: $|x|\le0.1$).}
\label{FigureA2}
\end{figure}

\begin{figure}[pos=htbp]
\centering
\includegraphics[width=\textwidth]{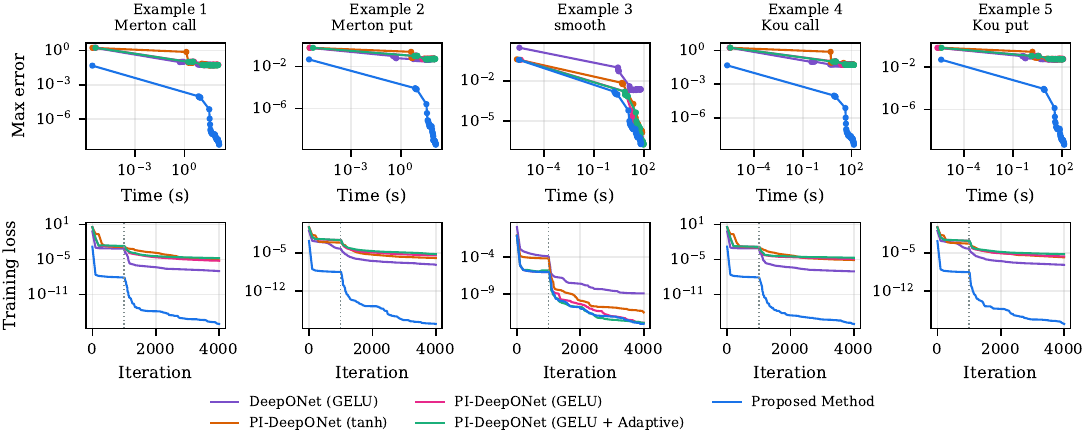}
\caption{Five development models: error vs.\ time (top) and loss vs.\ iteration (bottom).}
\label{FigureA3}
\end{figure}

\begin{figure}[pos=htbp]
\centering
\includegraphics[width=\textwidth]{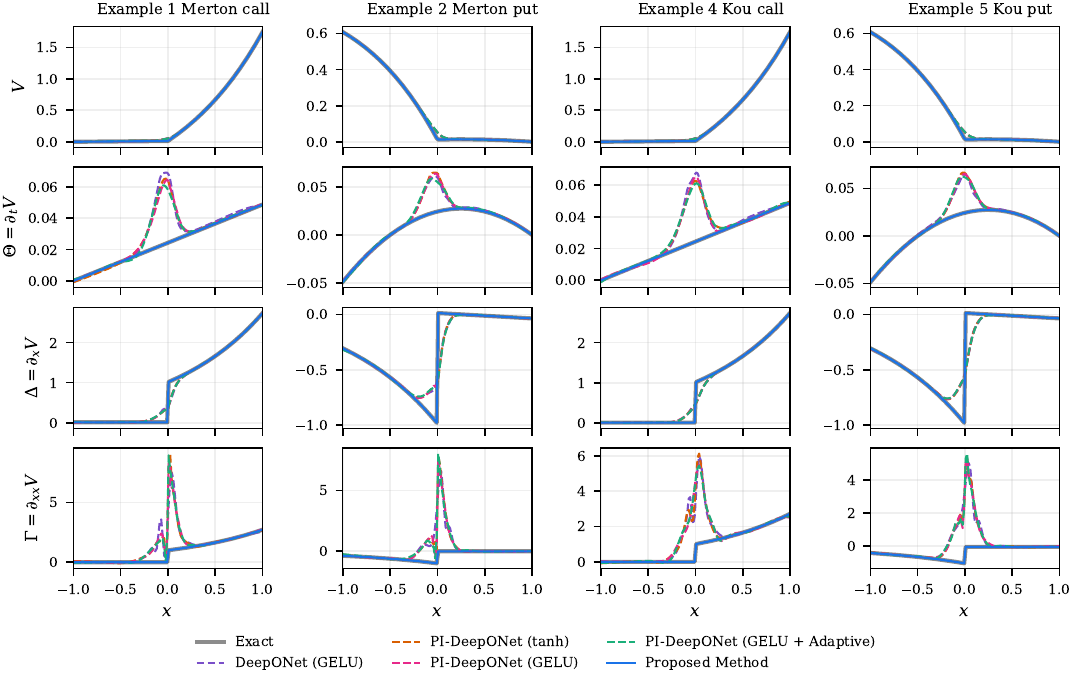}
\caption{Option value $V$ and Greeks ($\Theta,\Delta,\Gamma$) of the five models across $x$.}
\label{FigureA4}
\end{figure}

The final design was reached in five steps, each changing one component of the previous model. To keep the steps comparable, all five models use the same $3\times64$ DeepONet (29\,313 parameters), the same 700 LHS collocation points with 100 initial and 100 boundary points, the same 200-interval quadrature with 32 time levels and the same optimiser budget (1000 Adam steps, then up to three rounds of 1000 L-BFGS iterations). Each model is run with six seeds on Examples~1--5, on two genuine pricing problems ($F=0$), and as a parametric operator on ten unseen Merton parameter sets. Table~\ref{TableA1} summarises the results; Tables~\ref{TableA2} and \ref{TableA3} give the full comparison (errors, Greeks, cost, genuine prices and the parametric operator), and Figs.~\ref{FigureA1}--\ref{FigureA4} show them.

\begin{table}[pos=htbp]
\centering\scriptsize\setlength{\tabcolsep}{2.4pt}
\caption{Five development steps: maximum error on Examples 1--5, genuine prices ($F=0$) and the parametric operator, with Gamma MSE and time on Example~5 (6 seeds).}
\label{TableA1}
\begin{tabular}{@{}cl ccccc ccc cr@{}}
\toprule
 & & \multicolumn{5}{c}{Examples 1--5} & \multicolumn{2}{c}{$F=0$} & Param. & \multicolumn{2}{c}{Example 5} \\
\cmidrule(lr){3-7}\cmidrule(lr){8-9}\cmidrule(lr){10-10}\cmidrule(l){11-12}
Step & Model & 1 & 2 & 3 & 4 & 5 & Merton & Kou & Merton & $\Gamma$ MSE & Time (s) \\
\midrule
1 & DeepONet (GELU) & \e{5.4}{2} & \e{4.8}{2} & \e{2.3}{3} & \e{5.5}{2} & \e{5.2}{2} & \e{4.2}{3} & \e{5.1}{3} & \e{1.3}{2} & 2.1 & 58 \\
2 & PI-DeepONet (tanh) & \e{5.2}{2} & \e{5.1}{2} & \e{8.4}{7} & \e{5.4}{2} & \e{5.5}{2} & \e{9.6}{3} & \e{9.7}{3} & \e{4.0}{2} & 1.8 & 101 \\
3 & PI-DeepONet (GELU) & \e{5.2}{2} & \e{5.1}{2} & \e{3.4}{7} & \e{5.4}{2} & \e{5.5}{2} & \e{6.4}{3} & \e{6.2}{3} & \e{2.5}{2} & 1.8 & 118 \\
4 & PI-DeepONet (GELU+Adaptive) & \e{5.1}{2} & \e{5.2}{2} & \e{3.2}{7} & \e{5.3}{2} & \e{5.3}{2} & \e{7.2}{3} & \e{6.7}{3} & \e{2.6}{2} & 1.8 & 109 \\
5 & Proposed Method & \textbf{\e{8.2}{9}} & \textbf{\e{1.3}{9}} & \textbf{\e{2.5}{7}} & \textbf{\e{9.2}{9}} & \textbf{\e{1.5}{9}} & \textbf{\e{3.9}{4}} & \textbf{\e{3.3}{4}} & \textbf{\e{9.2}{4}} & \textbf{\e{1.2}{14}} & 125 \\
\bottomrule
\end{tabular}
\par\smallskip\parbox{\linewidth}{\footnotesize Step 1: DeepONet trained by regression on a $128\times128$ FDM solution (time includes the FDM solve). Steps 2--4: soft physics-informed loss (PIDE residual plus initial and boundary penalties); Adaptive: residual-based adaptive resampling every 250 steps. Step 5: the lift of Section~\ref{sec:ansatz}. For every kinked example, the error of step 5 is below that of each other step in all six seed pairs (two-sided paired Wilcoxon signed-rank test \cite{wilcoxon1945individual}, $p=0.031$, the smallest value possible with six pairs).}
\end{table}

\begin{table}[pos=htbp]
\centering\scriptsize\setlength{\tabcolsep}{2.6pt}
\caption{Five development steps on Examples 1--5 (6 seeds): errors, IC/BC MSE, Greek MSE away from the strike ($|x|>0.05$, $t\ge0.05$), time and Wilcoxon $p$-value against the Proposed Method.}
\label{TableA2}
\resizebox{\textwidth}{!}{%
\begin{tabular}{@{}ll cccc ccc rr@{}}
\toprule
 & & \multicolumn{4}{c}{Price} & \multicolumn{3}{c}{Greeks MSE} & & \\
\cmidrule(lr){3-6}\cmidrule(lr){7-9}
Problem & Model & Max error & Relative $L_2$ error & MSE & IC/BC MSE & $\Delta$ & $\Gamma$ & $\Theta$ & Time (s) & $p$ \\
\midrule
Ex.~1 Merton call & DeepONet (GELU) & \e{5.4}{2} & \e{1.4}{2} & \e{7.5}{5} & \e{2.0}{7} & \e{4.3}{3} & \e{8.4}{1} & \e{9.5}{5} & 54.4 & 0.031 \\
 & PI-DeepONet (tanh) & \e{5.2}{2} & \e{1.3}{2} & \e{6.6}{5} & \e{1.0}{6} & \e{3.8}{3} & \e{7.2}{1} & \e{8.9}{5} & 94.5 & 0.031 \\
 & PI-DeepONet (GELU) & \e{5.2}{2} & \e{1.3}{2} & \e{6.6}{5} & \e{9.6}{7} & \e{3.8}{3} & \e{7.2}{1} & \e{8.8}{5} & 108.3 & 0.031 \\
 & PI-DeepONet (GELU+Adaptive) & \e{5.1}{2} & \e{1.3}{2} & \e{6.5}{5} & \e{8.5}{7} & \e{3.8}{3} & \e{7.3}{1} & \e{9.1}{5} & 108.3 & 0.031 \\
 & Proposed Method & \textbf{\e{8.2}{9}} & \textbf{\e{4.0}{9}} & \textbf{\e{7.6}{18}} & \e{6.3}{18} & \e{7.2}{16} & \e{9.8}{14} & \e{2.0}{16} & 106.2 & -- \\
\midrule
Ex.~2 Merton put & DeepONet (GELU) & \e{4.8}{2} & \e{2.6}{2} & \e{5.6}{5} & \e{5.8}{8} & \e{3.1}{3} & \e{5.7}{1} & \e{7.1}{5} & 58.5 & 0.031 \\
 & PI-DeepONet (tanh) & \e{5.1}{2} & \e{2.7}{2} & \e{6.1}{5} & \e{2.6}{7} & \e{3.5}{3} & \e{6.5}{1} & \e{8.2}{5} & 96.4 & 0.031 \\
 & PI-DeepONet (GELU) & \e{5.1}{2} & \e{2.7}{2} & \e{6.1}{5} & \e{3.4}{7} & \e{3.4}{3} & \e{6.4}{1} & \e{8.2}{5} & 103.3 & 0.031 \\
 & PI-DeepONet (GELU+Adaptive) & \e{5.2}{2} & \e{2.8}{2} & \e{6.4}{5} & \e{4.7}{7} & \e{3.6}{3} & \e{6.7}{1} & \e{8.6}{5} & 109.1 & 0.031 \\
 & Proposed Method & \textbf{\e{1.3}{9}} & \textbf{\e{1.8}{9}} & \textbf{\e{3.4}{19}} & 0.0 & \e{3.5}{17} & \e{1.1}{14} & \e{1.3}{17} & 111.7 & -- \\
\midrule
Ex.~3 smooth & DeepONet (GELU) & \e{2.3}{3} & \e{1.0}{3} & \e{8.4}{7} & \e{1.3}{9} & \e{1.0}{5} & \e{7.3}{4} & \e{2.1}{6} & 57.9 & 0.031 \\
 & PI-DeepONet (tanh) & \e{8.4}{7} & \e{3.1}{7} & \e{1.0}{13} & 0.0 & \e{1.0}{11} & \e{3.4}{9} & \e{1.3}{12} & 69.4 & 0.062 \\
 & PI-DeepONet (GELU) & \e{3.4}{7} & \e{1.2}{7} & \e{1.5}{14} & 0.0 & \e{1.7}{12} & \e{5.7}{10} & \e{3.1}{13} & 71.3 & 0.094 \\
 & PI-DeepONet (GELU+Adaptive) & \e{3.2}{7} & \e{1.2}{7} & \e{1.1}{14} & 0.0 & \e{9.9}{13} & \e{3.0}{10} & \e{2.8}{13} & 79.1 & 0.312 \\
 & Proposed Method & \textbf{\e{2.5}{7}} & \textbf{\e{8.8}{8}} & \textbf{\e{6.4}{15}} & 0.0 & \e{6.7}{13} & \e{2.5}{10} & \e{2.1}{13} & 66.5 & -- \\
\midrule
Ex.~4 Kou call & DeepONet (GELU) & \e{5.5}{2} & \e{1.3}{2} & \e{7.3}{5} & \e{1.9}{7} & \e{4.4}{3} & \e{7.2}{1} & \e{8.5}{5} & 58.8 & 0.031 \\
 & PI-DeepONet (tanh) & \e{5.4}{2} & \e{1.3}{2} & \e{6.8}{5} & \e{9.9}{7} & \e{4.2}{3} & \e{7.2}{1} & \e{8.5}{5} & 116.8 & 0.031 \\
 & PI-DeepONet (GELU) & \e{5.4}{2} & \e{1.3}{2} & \e{6.7}{5} & \e{4.8}{7} & \e{4.1}{3} & \e{7.0}{1} & \e{8.2}{5} & 110.2 & 0.031 \\
 & PI-DeepONet (GELU+Adaptive) & \e{5.3}{2} & \e{1.3}{2} & \e{6.7}{5} & \e{7.2}{7} & \e{4.0}{3} & \e{7.1}{1} & \e{8.3}{5} & 125.9 & 0.031 \\
 & Proposed Method & \textbf{\e{9.2}{9}} & \textbf{\e{4.4}{9}} & \textbf{\e{1.1}{17}} & \e{6.5}{18} & \e{1.2}{15} & \e{1.8}{13} & \e{2.3}{16} & 131.4 & -- \\
\midrule
Ex.~5 Kou put & DeepONet (GELU) & \e{5.2}{2} & \e{2.8}{2} & \e{6.4}{5} & \e{8.1}{8} & \e{3.8}{3} & \e{6.2}{1} & \e{7.2}{5} & 58.1 & 0.031 \\
 & PI-DeepONet (tanh) & \e{5.5}{2} & \e{2.9}{2} & \e{6.7}{5} & \e{2.3}{7} & \e{4.1}{3} & \e{6.9}{1} & \e{8.1}{5} & 101.2 & 0.031 \\
 & PI-DeepONet (GELU) & \e{5.5}{2} & \e{2.9}{2} & \e{6.9}{5} & \e{2.4}{7} & \e{4.1}{3} & \e{6.9}{1} & \e{8.2}{5} & 118.1 & 0.031 \\
 & PI-DeepONet (GELU+Adaptive) & \e{5.3}{2} & \e{2.9}{2} & \e{6.8}{5} & \e{3.7}{7} & \e{4.1}{3} & \e{6.8}{1} & \e{8.2}{5} & 108.8 & 0.031 \\
 & Proposed Method & \textbf{\e{1.5}{9}} & \textbf{\e{1.9}{9}} & \textbf{\e{4.6}{19}} & 0.0 & \e{4.6}{17} & \e{1.3}{14} & \e{1.5}{17} & 125.2 & -- \\
\bottomrule
\end{tabular}}
\end{table}

\begin{table}[pos=htbp]
\centering\scriptsize\setlength{\tabcolsep}{3pt}
\caption{Five development steps: cost on Example~5, genuine prices and parametric operator. Offline: FDM solve for step~1; break-even: parameter sets after which the operator beats Crank--Nicolson.}
\label{TableA3}
\resizebox{\textwidth}{!}{%
\begin{tabular}{@{}l rrrc cc ccr@{}}
\toprule
 & \multicolumn{4}{c}{Example 5} & \multicolumn{2}{c}{$F=0$, max error} & \multicolumn{3}{c}{Parametric operator} \\
\cmidrule(lr){2-5}\cmidrule(lr){6-7}\cmidrule(l){8-10}
Model & Memory (MB) & Offline (s) & Train (s) & Max error & Merton call & Kou put & Mean max error & Worst & Break-even \\
\midrule
DeepONet (GELU) & 9.9 & 4.8 & 53.3 & \e{5.2}{2} & \e{4.2}{3} & \e{5.1}{3} & \e{1.3}{2} & \e{1.8}{2} & 66 \\
PI-DeepONet (tanh) & 29.3 & 0.0 & 101.2 & \e{5.5}{2} & \e{9.6}{3} & \e{9.7}{3} & \e{4.0}{2} & \e{4.5}{2} & 381 \\
PI-DeepONet (GELU) & 55.9 & 0.0 & 118.1 & \e{5.5}{2} & \e{6.4}{3} & \e{6.2}{3} & \e{2.5}{2} & \e{2.9}{2} & 245 \\
PI-DeepONet (GELU+Adaptive) & 55.9 & 0.0 & 108.8 & \e{5.3}{2} & \e{7.2}{3} & \e{6.7}{3} & \e{2.6}{2} & \e{2.9}{2} & 491 \\
Proposed Method & 63.5 & 0.0 & 125.2 & \textbf{\e{1.5}{9}} & \textbf{\e{3.9}{4}} & \textbf{\e{3.3}{4}} & \textbf{\e{9.2}{4}} & \textbf{\e{1.5}{3}} & 400 \\
\bottomrule
\end{tabular}}
\end{table}

\emph{Step 1: DeepONet trained on data.} The obvious first choice is to train the DeepONet by regression on solutions from a grid solver. Trained on the $128\times128$ FDM solution, the network reproduces the FDM, including its error: $4.8$--$\e{5.5}{2}$ on the kinked examples and $\e{2.3}{3}$ on the smooth one, which are the errors of the teacher itself (Remark~\ref{rem:fdm}). A data-driven operator cannot be more accurate than the data it is given, and the error maps of Figure~\ref{FigureA1} (first row) show the same ridge along the strike as the FDM.

\emph{Step 2: physics-informed training.} Replacing the data by the PIDE residual and penalties on the initial and boundary conditions removes the need for a solver. On the smooth Example~3 this works well ($\e{8.4}{7}$, about 2700 times better than step~1), but on the kinked examples the error stays at $5.1$--$\e{5.5}{2}$, the level of PINN~\cite{bansal2026application}. Figure~\ref{FigureA3} shows that the loss stops decreasing early in the Adam stage and that L-BFGS does not move it. The operator form alone does not solve the problem.

\emph{Step 3: GELU activation.} Changing tanh to GELU improves Example~3 by a factor of 2.5 ($\e{3.4}{7}$), the genuine prices by a factor of about 1.5 and the parametric operator from $\e{4.0}{2}$ to $\e{2.5}{2}$, but it leaves the kinked examples unchanged. The activation is not what limits the error.

\emph{Step 4: adaptive sampling.} If the plateau were due to too few points near the strike, placing points where the residual is large should lower it. Residual-based adaptive resampling does move the points towards the strike, yet the error stays at $5.1$--$\e{5.3}{2}$ and the strike profile (Figure~\ref{FigureA2}) is unchanged: the error peaks at about $5\times10^{-2}$ at $x=0$ and falls to $10^{-4}$--$10^{-3}$ away from it for steps 1--4. The error does not respond to where the points are, so the limit lies in what the network can represent, not in how it is sampled.

\emph{Step 5: the payoff lift.} Keeping the network, activation, points and optimiser of step~3 and adding only the lift of Section~\ref{sec:ansatz} lowers the error on the four kinked examples to $1.3$--$\e{9.2}{9}$, a factor of about $10^{7}$ (Table~\ref{TableA1}). The ridge disappears from the error maps (Figure~\ref{FigureA1}, last row), the strike profile becomes flat at about $10^{-9}$ (Figure~\ref{FigureA2}), and the loss keeps decreasing through the whole L-BFGS stage (Figure~\ref{FigureA3}). The Greeks show the reason most clearly (Figure~\ref{FigureA4}): steps 1--4 replace the jump of $\Delta$ at the strike by a smooth ramp and produce a spike in $\Gamma$ of height 5--8 and a bump in $\Theta$, while the Proposed Method follows the jump, because the jump is part of the lift. The Gamma MSE on Example~5 falls from about 2 to $\e{1.2}{14}$. On the smooth Example~3 the lift has nothing to remove and the error is of the same order as in steps 3--4 (the paired test gives $p=0.09$--$0.31$, i.e.\ no significant difference). On the genuine prices, where the reference is the continuous problem, the Proposed Method is 11--29 times more accurate than steps 1--4, and as a parametric operator it is 14--43 times more accurate. Its training time (106--131\,s) is close to that of steps 2--4 (94--126\,s), so the gain costs no extra time.

Tables~\ref{TableA2} and \ref{TableA3} confirm this picture with every measure. The data on the initial and boundary lines are met to $10^{-8}$--$10^{-6}$ (MSE) by the four soft-loss models, and exactly, or to $10^{-18}$ where the boundary terms stay in the loss, by the Proposed Method. The Greeks are compared away from the strike and from $t=0$, where they are smooth, and still differ by many orders: for steps 1--4 the MSE is $3$--$\e{4.4}{3}$ for $\Delta$, 0.6--0.8 for $\Gamma$ and $10^{-4}$ for $\Theta$, against $10^{-17}$--$10^{-15}$, $10^{-14}$--$10^{-13}$ and $10^{-17}$--$10^{-16}$ for the Proposed Method, so the error made at the kink spreads into the whole domain. The paired test gives $p=0.031$ for every comparison on the four kinked examples, the smallest value possible with six seeds; on Example~3 only the data-trained DeepONet is significantly worse. In cost (Table~\ref{TableA3}), the data-trained DeepONet is the cheapest (9.9\,MB, 53\,s, of which 4.8\,s for the FDM solve) because it needs no derivatives in the loss; the physics-informed models need 29--64\,MB, GELU taking more memory than tanh because its higher derivatives are more expensive to store, and train in 101--125\,s. The Proposed Method is the most accurate model on the genuine prices (11--29 times) and as a parametric operator (14--43 times on average, 12--30 times in the worst case), and it becomes cheaper than Crank--Nicolson after 400 new parameter sets.

\begin{figure}[pos=htbp]
\centering
\includegraphics[width=0.58\textwidth]{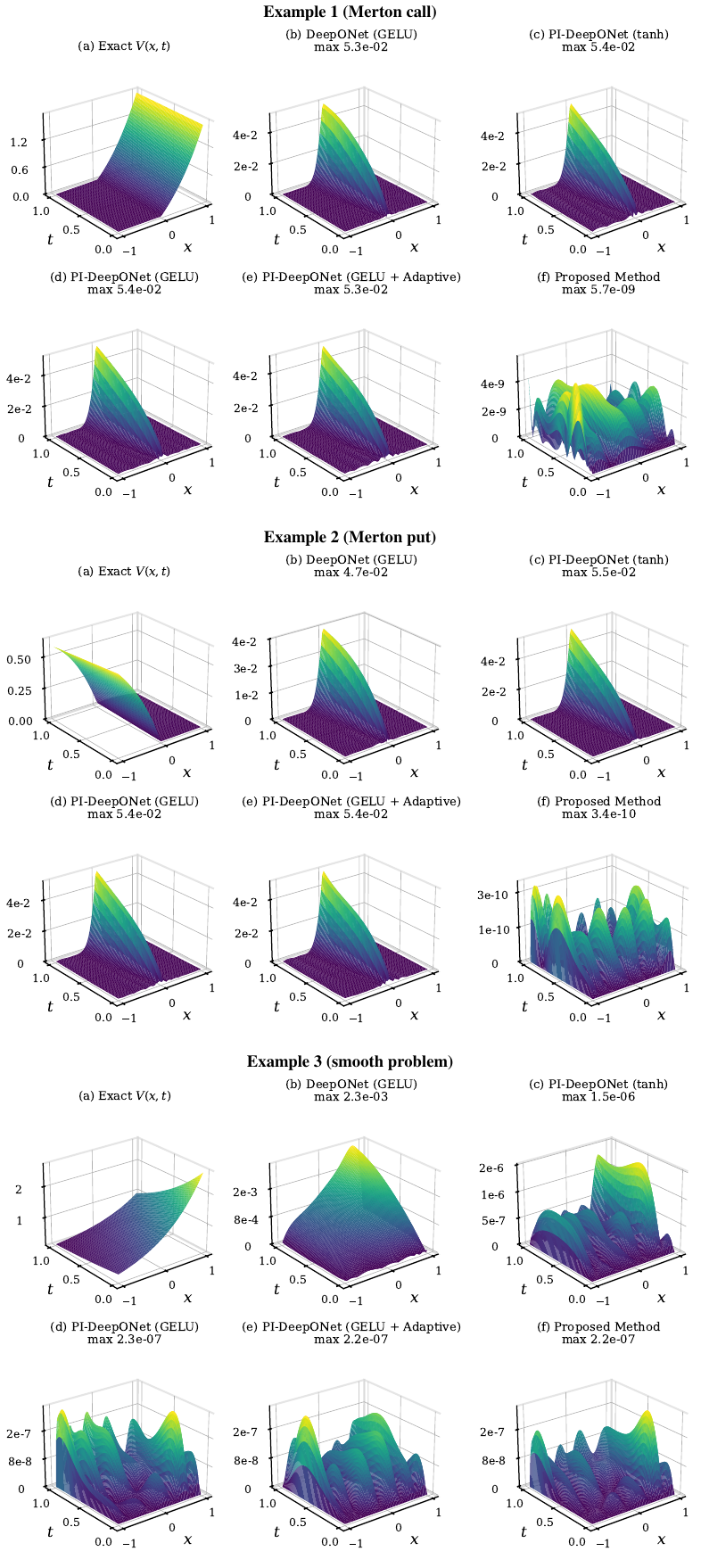}
\caption{Examples~1--3: exact price and 3D error surfaces of the five development models.}
\label{FigureA5}
\end{figure}

\begin{figure}[pos=htbp]
\centering
\includegraphics[width=0.58\textwidth]{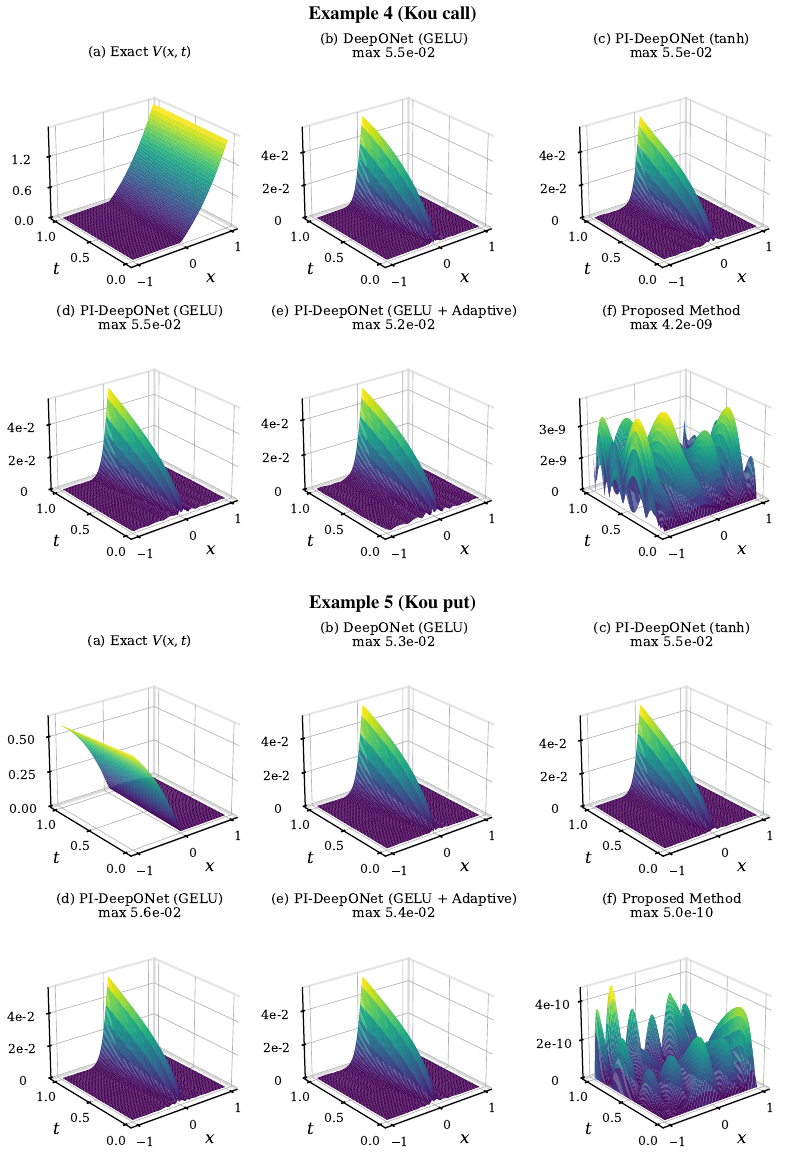}
\caption{Examples~4--5: exact price and 3D error surfaces of the five development models.}
\label{FigureA6}
\end{figure}

Figs.~\ref{FigureA5} and \ref{FigureA6} show the error surfaces of the five models on each example. For steps 1--4 the error is a single ridge along the strike $x=0$ that is zero at $t=0$, where the payoff is imposed, grows with the time to maturity and reaches about $5\times10^{-2}$ at $t=T$; its shape hardly changes from one step to the next, which is why the four steps give nearly the same maximum error. For the Proposed Method the ridge is gone and what remains is a low, irregular surface of height $10^{-10}$--$10^{-9}$ spread over the whole domain, the typical pattern of an optimiser-limited rather than a kink-limited error. On the smooth Example~3 the data-trained DeepONet has a broad error of order $10^{-3}$ inherited from the grid solution, while all physics-informed models give small, spread-out errors of order $10^{-7}$ to $10^{-6}$ that differ mainly in level.

These results fix the final design. The lift is the decisive component. GELU is kept because it helps on smooth problems and, with the lift, gives a nine times smaller error than tanh (Table~\ref{Table6}). LHS is kept because adaptive sampling costs time without lowering the error. Double-precision L-BFGS on the GPU is kept because it takes the $10^{-4}$ reached by Adam down to $10^{-9}$.

\FloatBarrier
\setcounter{figure}{0}\setcounter{table}{0}
\renewcommand{\thetable}{B.\arabic{table}}\renewcommand{\thefigure}{B.\arabic{figure}}
\refstepcounter{section}
\section*{Appendix B. Choice of network depth and width}
\label{app:arch}
\begin{figure}[pos=htbp]
\centering
\includegraphics[width=0.92\textwidth]{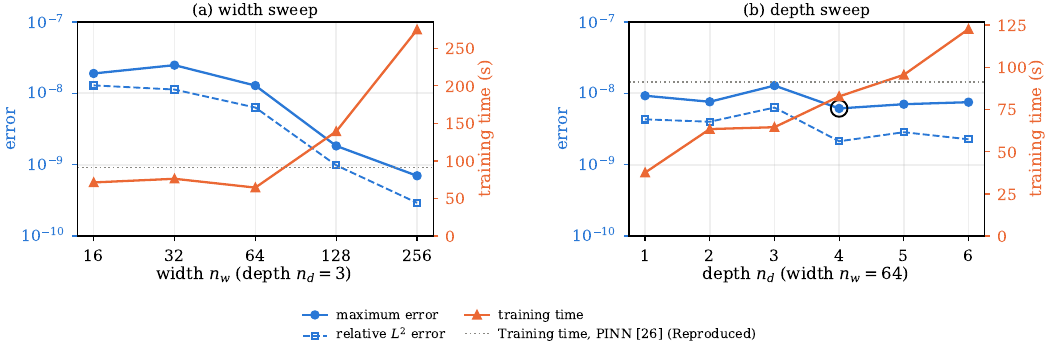}
\caption{Width and depth sweeps on Example~1 vs.\ PINN~\cite{bansal2026application} reproduced training time.}
\label{FigureB1}
\end{figure}

Table~\ref{TableB1} and Figure~\ref{FigureB1} vary the width $n_w$ of the branch and trunk networks at depth $n_d=3$, and the depth at width 64, on Example~1 with two seeds per network. All networks end between $\e{3.7}{10}$ and $\e{2.7}{8}$, so the size of the network moves the error by less than two orders of magnitude, while the solution form moved it by six. Wider networks are more accurate but slower: $3\times256$ is 30 times more accurate than $3\times64$ but trains 5.3 times longer and needs 3.5 times more memory. Five networks train faster than PINN~\cite{bansal2026application} reproduced on the same GPU; of these, $4\times64$ is the most accurate ($\e{6.2}{9}$, 126\,s), followed by $2\times64$ and $3\times64$. The differences among the two-, three- and four-layer networks (a factor of 1.8) are of the same size as the seed-to-seed spread of $3\times64$ over five seeds, so we keep $3\times64$, the fastest of the three, as the default.

\begin{table}[pos=htbp]
\centering\footnotesize\setlength{\tabcolsep}{3.2pt}
\caption{Depth $n_d$ and width $n_w$ of branch and trunk nets on Example~1 (2 seeds, T4 GPU). Memory per training step; inference on the $128\times128$ grid; speed-up: PINN~\cite{bansal2026application} reproduced training time over network training time on the same GPU. Run under a two-jobs-per-GPU batch schedule; dedicated single-GPU times are reported in Table~\ref{TableCost}.}
\label{TableB1}
\begin{tabular}{@{}lrcccrrr@{}}
\toprule
Network & Parameters & Max error & Relative $L_2$ error & Time (s) & Memory (MB) & Inference (ms) & Speed-up \\
\midrule
PINN~\cite{bansal2026application} reproduced ($6\times20$) & 2\,181 & \e{5.5}{2} & \e{1.3}{2} & 140 & 159 & 5.7 & 1.00 \\
\midrule
PI-DeepONet $3\times16$ & 4\,353 & \e{2.7}{8} & \e{1.5}{8} & 134 & 21 & 2.4 & 1.04 \\
PI-DeepONet $3\times32$ & 10\,625 & \e{2.3}{8} & \e{1.2}{8} & 144 & 33 & 4.7 & 0.97 \\
\textbf{PI-DeepONet $3\times64$} & \textbf{29\,313} & \textbf{\e{1.1}{8}} & \textbf{\e{4.4}{9}} & \textbf{105} & \textbf{56} & \textbf{7.1} & \textbf{1.33} \\
PI-DeepONet $3\times128$ & 91\,265 & \e{1.7}{9} & \e{9.5}{10} & 239 & 99 & 12.4 & 0.59 \\
PI-DeepONet $3\times256$ & 313\,473 & \e{3.7}{10} & \e{2.3}{10} & 559 & 198 & 51.0 & 0.25 \\
\midrule
PI-DeepONet $1\times64$ & 12\,673 & \e{2.5}{8} & \e{6.9}{9} & 74 & 26 & 1.9 & 1.89 \\
PI-DeepONet $2\times64$ & 20\,993 & \e{8.6}{9} & \e{3.7}{9} & 114 & 41 & 4.7 & 1.23 \\
PI-DeepONet $4\times64$ & 37\,633 & \e{6.2}{9} & \e{2.7}{9} & 126 & 72 & 4.0 & 1.11 \\
PI-DeepONet $5\times64$ & 45\,953 & \e{5.0}{9} & \e{2.3}{9} & 164 & 87 & 7.4 & 0.85 \\
PI-DeepONet $6\times64$ & 54\,273 & \e{5.3}{9} & \e{1.9}{9} & 208 & 104 & 11.6 & 0.67 \\
\bottomrule
\end{tabular}
\end{table}

\FloatBarrier
\section*{Declaration of Generative AI and AI-assisted Technologies in the Writing Process}

During the preparation of this manuscript, the authors used ChatGPT solely for language polishing and grammatical correction. After using this tool, the authors carefully reviewed, revised, and validated the content. The authors take full responsibility for the scientific integrity and content of the published article.

\section*{Author Declaration}
The authors have no conflicts of interest to disclose.

\section*{Data Availability}
The benchmark problems and their parameters are those of Bansal et al.\ \cite{bansal2026application} and Rohan et al.\ \cite{rohan2026american}. The market data are public quotes from Yahoo Finance; they are downloaded at run time by the code and are not redistributed, in line with the provider's terms of use, while the calibrated model parameters used here are included in the code repository.

\section*{Code Availability}
The source code (JAX), the scripts and Kaggle notebooks that reproduce every table and figure, including the model variants of Appendix~\ref{sec:development}, and automated tests are hosted at \url{https://github.com/BiswanathB/PI-DeepONet-Finance} and will be made publicly available under the MIT licence upon acceptance of the manuscript.


\end{document}